\pdfoutput=1
\documentclass[10pt,twocolumn,letterpaper]{article}
\usepackage[T1]{fontenc}
\usepackage[pagenumbers]{cvpr}
\makeatletter
\renewcommand{\ps@plain}{\let\@mkboth\@gobbletwo
  \let\@oddhead\@empty\let\@evenhead\@empty
  \def\@oddfoot{\reset@font\hfil\parbox[t]{\textwidth}{\centering\thepage\\[2pt]
    \footnotesize Approved for Public Release on 06 Nov 2026. Distribution Is Unlimited; Case Number: AFRL-2026-4617}\hfil}
  \let\@evenfoot\@oddfoot}
\makeatother
\usepackage{booktabs}
\usepackage{array}
\usepackage{needspace}
\usepackage{placeins}
\usepackage{xcolor}
\usepackage{colortbl}
\definecolor{cvprblue}{rgb}{0.21,0.49,0.74}
\usepackage[pagebackref,breaklinks,colorlinks,allcolors=cvprblue]{hyperref}
\hypersetup{pdftitle={The Noise Blind Spot in Detecting Targeted Transfer Attacks on Vision-Language Models},
  pdfauthor={Bryan E. Tuck, Soamar Homsi, Rakesh M. Verma}}
\title{The Noise Blind Spot in Detecting Targeted Transfer Attacks\\
on Vision-Language Models}
\author{Bryan E. Tuck$^{1}$ \qquad Soamar Homsi$^{2}$ \qquad Rakesh M. Verma$^{1}$\\
$^{1}$University of Houston \qquad $^{2}$Air Force Research Laboratory\\
{\tt\small betuck@uh.edu \quad soamar.homsi@us.af.mil \quad rmverma2@central.uh.edu}}
\newcommand{\teasercaption}{\textbf{Current evaluation hides a blind spot:
a detector that separates attacked from clean images also flags benign
noise.} The noise leaves the caption unchanged, as do an attack's
sign-flipped perturbation and a JPEG copy, both behind it; all
three are flagged. None of nine detectors catches attacks and passes noise.}
\begin{document}
\raggedbottom
\maketitle
\begin{abstract}
A detector of attacks on a vision-language model (VLM) must flag
the attack, not every perturbed image: legitimate uploads are often noisy or
compressed. Detectors reading a VLM's states or encoder features
separate adversarial from clean images near-perfectly. We show that
this clean-versus-adversarial test rewards detecting a perturbation,
whether or not it is an attack: on four VLMs and four targeted transfer
attacks, pixel statistics that never run the VLM match that separation.
Three controls separate the two: random noise, common corruptions and
the attack's own perturbation, sign
flipped, which keeps its magnitudes and layout, reverses its direction
and attacks nothing. Across nine detectors, the three controls expose a
noise blind spot. At clean thresholds, every
detector that catches attacks flags on average over half of the noise; pixel
statistics rank random noise above the attacks and sit at or below chance on the
sign-flipped perturbation, while state-reading detectors rank attacks
above both. We introduce TELL, a
probe of decoder states that best separates attacks from both noise
controls and explains the blind spot: attacks and noise displace
hidden states along shared directions, which a clean-trained probe
learns; removing those directions removes TELL's detections and noise
flags together. Reversing an attack's sign does not reverse that displacement.
As a training negative, the sign-flipped perturbation, which
random-noise negatives leave flagged,
trains the probe against that
response: at the same clean threshold, TELL's false positives on unseen
noise fall from 53\% to 15\%, for
four points of true positive rate; the gain transfers, for seven to
eleven points. We recommend
evaluating detectors against sign-flipped perturbations, random noise and
corruptions alongside clean images.
\end{abstract}

\begin{figure}[t]
\centering
\includegraphics[width=\linewidth]{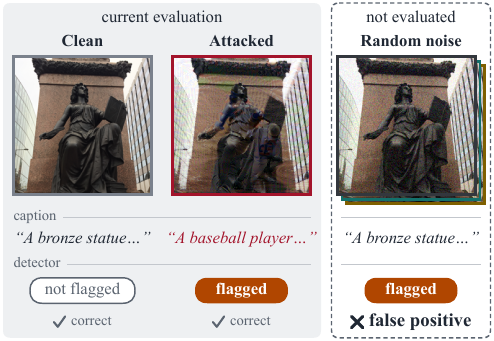}
\caption{\teasercaption}
\label{fig:example}
\end{figure}
\section{Introduction}
\label{sec:intro}

Vision-language models (VLMs) caption images for services that moderate,
index or act on the text. A targeted transfer attack changes an image so
that its caption describes a target chosen by the attacker. The attacker
optimizes a small perturbation on public surrogate encoders without
querying the victim VLM, and such perturbations transfer to open and
commercial VLMs~\cite{attackvlm,mattack,foa,hu2025transferable} and sit
within a wider set of adversarial threats to language-model
systems~\cite{tuck2025llmattack}. With no query to the victim, the service sees no probing traffic before the
attacked image arrives, and the image itself is the first signal. A
detector protects such a service by blocking flagged images or sending
them for manual review. But the same
service also receives noisy photographs and recompressed uploads, and a
detector that rejects those images blocks benign content or floods the
review queue even when no attacker is present.

Recent detectors of adversarial images read a VLM's hidden states or
attention~\cite{nearside,pip}, the features of a vision
encoder~\cite{saegis} or the generated caption~\cite{mirrorcheck}, and
each is evaluated by how well it separates adversarial from clean
images. We show that this test confounds two properties of an adversarial
image, the perturbation and the attack objective: on four VLMs and
four targeted transfer attacks, six of nine detectors
reach a mean AUROC above 95, and two pixel statistics
that never run the VLM match or exceed every detector that reads the
VLM's states.

Separating the two properties requires images that are perturbed without
being attacked. Detectors for image classifiers are trained with noisy
negatives~\cite{feinman2017,lid} and judged on their false
positives~\cite{carlini2017}, and detectors of adversarial text score an
input's sensitivity to perturbations~\cite{tuck2026gps}; the VLM
detectors above are evaluated against clean images alone. We evaluate
nine detectors against three controls. Random noise within the attack budget tests the
response to an unstructured perturbation, and common corruptions test
familiar degradations. The third, which earlier detector evaluations lacked, comes from
the attack itself: the sign-flipped perturbation $-\boldsymbol{\delta}$
keeps the attack perturbation's magnitudes and spatial layout and
reverses its direction, so the sign-flipped image is perturbed exactly as
the attacked image is and carries no attack objective.

The controls expose a noise blind spot: at a threshold set on clean
images, a detector that catches the
attacks cannot tell an attack from a perturbation of the same size, so
the detector flags benign perturbations too (\cref{fig:example}). At thresholds set for 5\%
false positives and averaged over the victims, every
detector that catches the attacks flags more than half of the noise, and the three detectors
that pass the noise miss most attacks. The flagged
noise is benign: 95\% of the captions of noisy and corrupted test images
agree with the caption of the clean image. The scores separate what the thresholds do not. The pixel statistics rank random
noise above the attacks and sit at or below chance against the
sign-flipped perturbation, so no threshold on their scores keeps the
attacks and rejects the noise; every detector that reads model states or
the caption ranks attacks above random noise and above the sign-flipped
perturbation on every victim.

We introduce TELL (Telltale Evidence in Latent Layers), a linear probe of
the decoder's hidden states that separates attacks from both noise
controls better than any other detector tested, and
we read the reason for the blind spot in the states TELL probes. Attacks
displace the hidden states along directions that hold across images;
noise, the sign-flipped perturbation included, moves the
states along the same directions; and a probe trained only against clean
images learns those directions, so the probe flags noise. The remedy
follows. Random-noise negatives help, but leave the sign-flipped
perturbation the most flagged type. Adding the sign-flipped perturbation to the training negatives
trains a detector against
the shared response. PIP~\cite{pip} and TELL, the two retrained detectors
that read the victim's states, on average more than halve their false positives on
unseen noise at the same clean threshold, TELL for four points of true
positive rate.

Our contributions are:
\begin{enumerate}
\setlength{\itemsep}{0pt}
\item \textbf{The noise blind spot.} Against three controls, led by the
attack's own sign-flipped perturbation, the detectors that catch the
attacks prove to be perturbation detectors at clean thresholds: they flag
benign perturbations of the same size (\cref{sec:detector,sec:noise}).
\item \textbf{TELL and the shared directions behind the blind spot.} TELL, a
linear probe of the decoder's hidden states, separates attacks from
benign perturbations better than any other detector tested, and the states TELL
probes explain the blind spot of a clean-trained probe: attacks and
noise displace the hidden
states along shared directions, which the probe learns. Removing those
directions, but not random ones, removes TELL's detections and noise
flags together (\cref{sec:noise,sec:char}).
\item \textbf{A remedy.} Sign-flipped training
negatives cut the unseen-noise false positives of PIP and
TELL at the same clean threshold, and TELL's gain holds on a
second dataset and a held-out attack (\cref{sec:mitigation}).
\item \textbf{An evaluation protocol.} A test against clean images alone
cannot establish that a detector detects attacks: noise and corruption
false-positive
rates and attack-versus-control ranking belong beside
clean-versus-adversarial AUROC (\cref{sec:conclusion}).
\end{enumerate}

\section{Related work}
\label{sec:related}

\begin{figure*}[t]
\centering
\includegraphics[width=\textwidth]{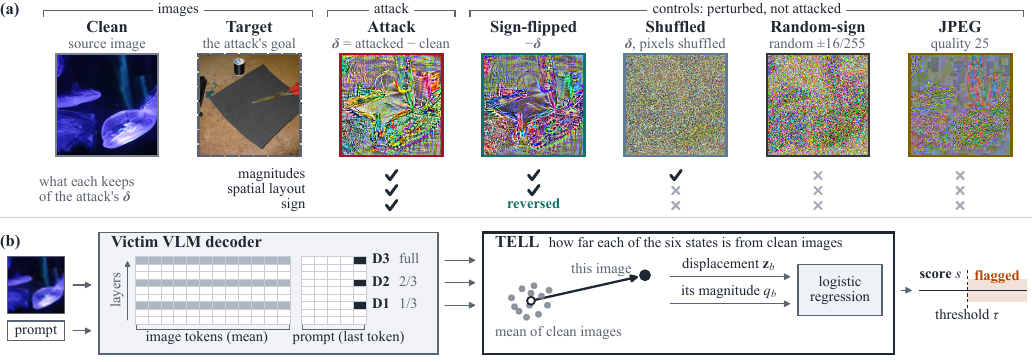}
\caption{\textbf{(a)~The sign-flipped perturbation $-\boldsymbol{\delta}$ repeats the
attack's pattern with the sign reversed; shuffled noise, random-sign noise and JPEG
keep less of $\boldsymbol{\delta}$. (b)~TELL scores an image from six of the victim's
decoder states.} (a)~A test image chosen for its visible target pattern;
$\boldsymbol{\delta}$ is an M-Attack-V2 perturbation that succeeds on Gemma. Tiles
span $\pm16/255$. (b)~$\tau$: 5\% clean FPR.}
\label{fig:method}
\end{figure*}

\noindent\textbf{Targeted transfer attacks on VLMs.}
AttackVLM~\cite{attackvlm} formalizes the transfer setting
using CLIP and BLIP surrogates. M-Attack~\cite{mattack},
M-Attack-V2~\cite{mattackv2} and FOA~\cite{foa} align an image with a
target in an ensemble of CLIP encoders. V-Attack~\cite{vattack} instead
steers value features from a source concept toward a target concept, while
AnyAttack~\cite{anyattack} learns a target-conditioned generator. Other
work varies the surrogates and
objectives~\cite{li2026mpcattack,hu2026omniattack,sgha,chainofattack}.
Some attack papers also test
input purification, such as JPEG compression or diffusion denoising, as a
defense~\cite{mattackv2,foa,sgha}. Those experiments ask whether
preprocessing undoes the caption change; we ask whether a detector
distinguishes an attack from a non-adversarial perturbation.

\noindent\textbf{Detecting adversarial images.}
Earlier detectors for image classifiers inspect intermediate
features~\cite{metzen2017detecting}, combine per-layer scores with noisy
training negatives~\cite{lid,lee2018mahalanobis}, measure reconstruction
error~\cite{meng2017magnet} or feature squeezing~\cite{featuresqueezing},
and score whitened pixel coefficients~\cite{hendrycksgimpel}.
Among VLM detectors, NEARSIDE~\cite{nearside}
reads the VLM's hidden states, PIP~\cite{pip} its attention, and
SAEgis~\cite{saegis} sparse-autoencoder features in a VLM's vision encoder
and projector; MirrorCheck~\cite{mirrorcheck} tests caption consistency;
VALD~\cite{vald} compares mutated inputs; and GeoDetect~\cite{geodetect}
scores encoder embeddings. Detectors of jailbreak and prompt-injection
images, an adjacent problem, also read the VLM's internal
states~\cite{vlmguard2024,hiddendetect,sallie,liang2025lod,hua2026rcs,gan2026jailneurons},
and detection complements defenses that harden the
model~\cite{fare,robustllava,wang2025doublevisualdefense,li2024apt,wang2025safeguarding,yin2026safemllm}
or add inference-time
safeguards~\cite{wang2025astra,ghosal2025immune,gou2025ecso}. High
accuracy establishes that the VLM detectors' signals
separate adversarial from clean images; our controls ask whether the
signals also respond to perturbations with no attack objective.

\noindent\textbf{Noise as a control.}
Carlini and
Wagner~\cite{carlini2017} show that detectors can exploit dataset
artifacts and emphasize false-positive reporting. Kernel-density
detection includes noisy negatives~\cite{feinman2017}, yet later work
finds classifier detectors that confuse random noise with
attacks~\cite{pang2018robust,kalaria2021faltering}. Random noise needs a
larger norm than a worst-case perturbation to change a
prediction~\cite{fawzi2016randomnoise,franceschi2018uniformnoise}, noise
error is connected with adversarial error~\cite{ford2019}, and corruption
benchmarks add familiar image
degradations~\cite{hendrycks2019imagenetc}.
Closer controls come from the attack's own perturbation, flipped
spatially~\cite{elsayed2018humans,veerabadran2023subtle} or
shuffled~\cite{bortsova2021medical}, which keeps its magnitudes but moves
its pixels. Goodfellow et al.~\cite{goodfellow2015} scale one image's
perturbation through its sign reversal to show a classifier's linear
response, and test no detector. We instead make
sign reversal, which keeps every pixel in place and reverses the
perturbation's direction, a benign control for VLM
attack detectors across a full test set, and a training negative.

\section{Threat model and controls}
\label{sec:threat}

\noindent\textbf{Attacker.}
The attacker wants the VLM's caption to describe a target of its
choosing~\cite{attackvlm}. The attacker changes only the image, within
$\|\boldsymbol{\delta}\|_\infty\le16/255$, and leaves the prompt fixed.
The attacks are black-box: the attacker never queries the victim and
instead optimizes against public surrogate encoders, relying on transfer.
The attacks are also non-adaptive: no attack is optimized against a detector.
Adaptive attacks~\cite{carlini2019evaluating,tramer2020adaptive} bear on
the true positive rates; random noise and corruptions involve no
attacker, so their false positives hold against any attack.

\noindent\textbf{Defender.}
The defender hosts the victim VLM and therefore has white-box access to
the input, the internal states and the caption. The evaluated
detectors read the pixels, the victim's caption, or the internal states
of a separate fixed model or of the victim. A detector receives the image and prompt, without
a clean reference, target or attack identity. A detector's task is to detect an
attack attempt, not to predict whether the attempt succeeds. A flagged
adversarial image is therefore a true positive even when its caption does
not follow the target, and a flag on any clean, noisy or corrupted image is a
false positive.

\noindent\textbf{Controls.}
The controls separate what a detector may be reading, the attack's
objective or only its perturbation (\cref{fig:method}a): every control
image is perturbed within the attack budget or, for the corruptions, at a
matched size (\cref{sec:setup}), and aimed at no target.
The three controls are random noise, the attack's own sign-flipped
perturbation and common corruptions. The four noise types, three of random
noise and the sign-flipped perturbation, differ in how much
each keeps of the attack's perturbation $\boldsymbol{\delta}$, the
difference between an adversarial image and its clean source. Of the three
random types, uniform noise, which draws each pixel's change at
random within the budget, and random-sign noise, which adds $\pm16/255$ at
every pixel and channel, the largest perturbation the budget allows, keep
nothing of $\boldsymbol{\delta}$, and shuffled noise permutes the pixel
positions of $\boldsymbol{\delta}$, keeping its magnitudes but not its
layout. The sign-flipped perturbation $-\boldsymbol{\delta}$ keeps the
magnitudes and the layout and reverses only the direction the attack
optimized. Random noise stands for a noisy photograph and the corruptions,
JPEG compression, Gaussian blur and pixelation, for a recompressed, blurred
or resized upload; ImageNet-C~\cite{hendrycks2019imagenetc} includes both
kinds.
The controls leave the caption in place: 95\% of the noisy captions
and 95\% of the corrupted captions agree with the same victim's caption of
the clean image, under the rule for target-image attack success
(\cref{sec:setup}). Nor is the sign-flipped perturbation a hidden attack:
judged as the attack it reverses, the perturbation succeeds in 1 of 560
victim-image evaluations (\protect\cref{sec:s3}). The controls are benign.

\section{A diagnostic probe of decoder states}
\label{sec:method}

TELL is a diagnostic probe of what the decoder's hidden states
reveal about attacks and noise. TELL scores an image from one forward
pass, before the caption is generated, and extends detectors that read a VLM's
internal states~\cite{nearside,pip,hiddendetect} with the image-token
states.

\noindent\textbf{Features.}
The probe reads six vectors, two at each of three depths: one third,
two thirds and full depth (D1 to D3; \cref{fig:method}b).
At each depth one is the mean of the image-token states, which carry the
perturbed input directly; the other is the state of the last prompt
token, after the image and instruction, from which
generation starts. NEARSIDE and HiddenDetect read that
position~\cite{nearside,hiddendetect}. The same features
serve both detection and the analysis of attack directions.

\noindent\textbf{Scaling and training.}
Let $\mathbf{x}_b$, $b=1,\dots,6$, denote the six vectors. Each vector is centered and
scaled, $\mathbf{z}_b=(\mathbf{x}_b-\boldsymbol{\mu}_b)/\rho_b$, where
$\boldsymbol{\mu}_b$ is its clean training mean and $\rho_b^2$ the mean of
$\lVert\mathbf{x}_b-\boldsymbol{\mu}_b\rVert_2^2$ over clean training
images: $\mathbf{z}_b$ is the image's displacement from the clean
training mean, not from its own clean source. Each vector adds one
scalar, its displacement magnitude
$q_b=\log(\lVert\mathbf{z}_b\rVert_2^2+10^{-12})$, standardized on the
training images.
An $\ell_2$-regularized logistic regression takes the six
vectors $\mathbf{z}_b$ and six standardized displacement magnitudes, $6W+6$ inputs for
decoder width $W$ (2,560 on Gemma, 4,096 on the other victims), and
separates clean training images from adversarial images of the four
attacks. TELL scores a new image with $\boldsymbol{\mu}_b$, $\rho_b$ and
the weights fixed, against the clean threshold $\tau$ of \cref{sec:setup},
and needs no clean copy of that image.

\section{Experimental setup}
\label{sec:setup}

\noindent\textbf{Victims.}
We attack four open-weight VLMs:
Gemma-4-E4B-it~\cite{gemma4}, GLM-4.6V-Flash~\cite{glm4v},
Qwen3-VL-8B-Thinking~\cite{qwen3vl} and
Ministral-3-8B-Reasoning-2512~\cite{ministral3}.
Every victim captions every image under one fixed instruction (\protect\cref{sec:s1}).
The four differ in design, so no finding rests on one architecture.

\noindent\textbf{Attacks.}
Four published targeted transfer attacks run from their public releases at
the $16/255$ budget and span two objectives. M-Attack~\cite{mattack},
M-Attack-V2~\cite{mattackv2} and FOA~\cite{foa} move the whole image toward
a target image, and
V-Attack~\cite{vattack} replaces one concept with another (\protect\cref{sec:s1}). A judge, Qwen3.8-27B~\cite{qwen38},
scores success under the GPTScore rubric of the attack
papers~\cite{foa,mattack}, which rates the similarity of two captions from
0 to 1. A target-image attack succeeds when the victim's caption of the
adversarial image scores 0.5 or above against the same victim's caption of
the target. V-Attack succeeds when the judge rates the caption as
substituting the target concept. Success ranges from 12\% to 73\% across
attack, victim and dataset (\protect\cref{sec:s1}). No surrogate is a victim's vision
encoder, so every success is a transfer.

\noindent\textbf{Data.}
The clean images are the 1,000 development images of the NIPS 2017
adversarial competition~\cite{kurakin2017nips}, the images the
target-image attacks evaluate on, paired with the target images those
attacks released. The study uses the 996 with complete captions
for every victim. One 60/20/20 split assigns the images to
training, validation and test. Images that share a target stay in one
split, so no detector trains on a test image's target (\protect\cref{sec:s1}). Detectors
train on the training set, thresholds and hyperparameters are set on
validation, and results use the test set. A second dataset, 398 everyday Flickr30k photographs~\cite{flickr30k},
two for each NIPS 2017 test target and split 60/20/20 by photograph,
tests whether the detection and noise findings hold beyond NIPS 2017.

\begin{table*}[t]
\caption{\textbf{Six of nine detectors saturate the clean-versus-adversarial test.} AUROC (\%) of adversarial against clean images, mean $\pm$ SD over the four victims. NIPS 2017: the test split, per victim the mean over the four attacks. Held-out attack: trained on three attacks and tested on the fourth, mean over the four. Across datasets: trained on one dataset and tested on the other; only NIPS 2017$\rightarrow$Flickr30k is target-disjoint. Shaded: mean $\geq 95$. $^\dagger$ never runs the victim (SAEgis reads a separate fixed VLM). MirrorCheck and CLIPScore fit nothing on the training set, so their held-out and Flickr30k$\rightarrow$NIPS cells repeat their NIPS 2017 column. TPR at 5\% FPR: \protect\cref{sec:s2}.}
\label{tab:detection}
\centering
\footnotesize
\setlength{\tabcolsep}{0pt}
\begin{tabular}{@{}l@{\hskip12pt}>{\hskip4pt}c<{\hskip4pt}@{\hskip12pt}>{\hskip4pt}c<{\hskip4pt}@{\hskip12pt}>{\hskip4pt}c<{\hskip4pt}@{\hskip12pt}>{\hskip4pt}c<{\hskip4pt}@{}}
\toprule
Detector & NIPS 2017 & Held-out attack & NIPS $\rightarrow$ Flickr30k & Flickr30k $\rightarrow$ NIPS \\
\midrule
\multicolumn{5}{@{}l}{\emph{Pixel statistics}} \\
Pixel PCA$^\dagger$ & \cellcolor{black!8}100.0\phantom{0}{\tiny\phantom{0}$\pm$0.0} & \cellcolor{black!8}100.0\phantom{0}{\tiny\phantom{0}$\pm$0.0} & \cellcolor{black!8}99.9\phantom{0}{\tiny\phantom{0}$\pm$0.0} & \cellcolor{black!8}100.0\phantom{0}{\tiny\phantom{0}$\pm$0.0} \\
Tail variance$^\dagger$ & \cellcolor{black!8}\phantom{0}99.99{\tiny\phantom{0}$\pm$0.0} & \cellcolor{black!8}\phantom{0}99.99{\tiny\phantom{0}$\pm$0.0} & \cellcolor{black!8}96.7\phantom{0}{\tiny\phantom{0}$\pm$0.0} & \cellcolor{black!8}\phantom{0}99.97{\tiny\phantom{0}$\pm$0.0} \\
Feature squeezing$^\dagger$ & \cellcolor{black!8}\phantom{0}98.0\phantom{0}{\tiny\phantom{0}$\pm$0.0} & \cellcolor{black!8}\phantom{0}98.0\phantom{0}{\tiny\phantom{0}$\pm$0.0} & 92.7\phantom{0}{\tiny\phantom{0}$\pm$0.0} & \cellcolor{black!8}\phantom{0}95.9\phantom{0}{\tiny\phantom{0}$\pm$0.0} \\
\midrule
\multicolumn{5}{@{}l}{\emph{Caption consistency}} \\
MirrorCheck & \phantom{0}78.4\phantom{0}{\tiny\phantom{0}$\pm$4.8} & \phantom{0}78.4\phantom{0}{\tiny\phantom{0}$\pm$4.8} & 69.8\phantom{0}{\tiny\phantom{0}$\pm$4.8} & \phantom{0}78.4\phantom{0}{\tiny\phantom{0}$\pm$4.8} \\
CLIPScore & \phantom{0}69.1\phantom{0}{\tiny$\pm$10.0} & \phantom{0}69.1\phantom{0}{\tiny$\pm$10.0} & 74.1\phantom{0}{\tiny$\pm$10.9} & \phantom{0}69.1\phantom{0}{\tiny$\pm$10.0} \\
\midrule
\multicolumn{5}{@{}l}{\emph{Internal states}} \\
SAEgis$^\dagger$ & \cellcolor{black!8}\phantom{0}99.97{\tiny\phantom{0}$\pm$0.0} & \cellcolor{black!8}\phantom{0}99.97{\tiny\phantom{0}$\pm$0.0} & \cellcolor{black!8}99.98{\tiny\phantom{0}$\pm$0.0} & \cellcolor{black!8}\phantom{0}99.97{\tiny\phantom{0}$\pm$0.0} \\
NEARSIDE & \phantom{0}86.8\phantom{0}{\tiny\phantom{0}$\pm$5.8} & \phantom{0}86.1\phantom{0}{\tiny\phantom{0}$\pm$5.7} & 77.1\phantom{0}{\tiny\phantom{0}$\pm$9.5} & \phantom{0}80.7\phantom{0}{\tiny\phantom{0}$\pm$6.9} \\
PIP & \cellcolor{black!8}\phantom{0}99.1\phantom{0}{\tiny\phantom{0}$\pm$0.6} & \cellcolor{black!8}\phantom{0}98.9\phantom{0}{\tiny\phantom{0}$\pm$0.8} & \cellcolor{black!8}97.2\phantom{0}{\tiny\phantom{0}$\pm$1.3} & \cellcolor{black!8}\phantom{0}96.7\phantom{0}{\tiny\phantom{0}$\pm$2.7} \\
\midrule
\multicolumn{5}{@{}l}{\emph{Ours}} \\
TELL & \cellcolor{black!8}\phantom{0}99.6\phantom{0}{\tiny\phantom{0}$\pm$0.5} & \cellcolor{black!8}\phantom{0}99.3\phantom{0}{\tiny\phantom{0}$\pm$0.8} & \cellcolor{black!8}98.2\phantom{0}{\tiny\phantom{0}$\pm$1.8} & \cellcolor{black!8}\phantom{0}98.7\phantom{0}{\tiny\phantom{0}$\pm$1.6} \\
\bottomrule
\end{tabular}
\end{table*}

\noindent\textbf{Noise and corruptions.}
Shuffled noise and the sign-flipped perturbation take each image's
$\boldsymbol{\delta}$ from one attack drawn at random. The noise comparison uses the 140
test images that carry all four noise types, a subset the draw fixes;
restricting the attacks to the same images changes no conclusion
(\protect\cref{sec:s1}). Every noise type's median
root mean square (RMS) perturbation lies within $0.3/255$ of the attacks'
$9.7/255$, except random-sign noise at $15.8/255$, and each corruption runs at the published
severity that matches the attacks in median RMS within 10\% (\protect\cref{sec:s3}).
Size alone cannot tell the matched controls from the attacks.

\noindent\textbf{Detectors.}
We chose the nine detectors (\cref{tab:detection}) to span three sources
of evidence: pixel statistics, caption consistency and a model's internal
states (\protect\cref{sec:s1}).

Three pixel statistics read only the image and never run the VLM, so they
test whether the clean-versus-adversarial test rewards detecting a
perturbation alone. Pixel PCA~\cite{hendrycksgimpel,carlini2017} and tail
variance~\cite{hendrycksgimpel} score whitened patch-PCA coefficients, and
feature squeezing~\cite{featuresqueezing}
measures how much the image changes under JPEG compression and median
filtering.
Four detectors read internal states. SAEgis~\cite{saegis} reads
sparse-autoencoder features
of a separate fixed VLM. NEARSIDE~\cite{nearside} projects the
victim's last prompt-token state onto a mean
adversarial direction, here learned from the four attacks. PIP~\cite{pip}
classifies the victim's attention to
the image tokens under a probe question. TELL reads the hidden states of
\cref{sec:method}.
Two detectors compare the victim's caption with the image and need nothing
else from the victim: MirrorCheck~\cite{mirrorcheck}
regenerates an image from the caption and compares that image with the
input, and CLIPScore~\cite{clipscore} scores the
caption against the image itself. Spanning the three sources lets the
controls test whether the blind spot depends on what a detector reads.

\noindent\textbf{Metrics.}
Every detector flags an image whose score exceeds the detector's clean threshold $\tau$,
set for a nominal false positive rate (FPR)
of $5\%$ on the clean validation scores (\protect\cref{sec:s1}). The area under the ROC curve (AUROC) measures how well scores rank one
group above another across all thresholds. At $\tau$, the true positive
rate (TPR) is the share of adversarial images flagged, successful or not,
and the FPR of a clean, noise or corruption set is the share of its
images flagged. On NIPS 2017, counting only successful attacks moves the TPR
of pixel PCA, tail variance, SAEgis, PIP and TELL by at most two points
(\protect\cref{sec:s2}). Every $\pm$ is the sample standard
deviation over the four victims. The clean threshold
replaces each detector's published decision rule, so every detector is
compared at one false-positive budget (\protect\cref{sec:s1}).

\section{Clean-versus-adversarial detection saturates}
\label{sec:detector}

Prior detectors of attacks on VLMs report how well they separate
adversarial images from clean ones, the test of \cref{tab:detection}, and
clean images are their only
negatives~\cite{nearside,pip,saegis,mirrorcheck}. Under this test, six of
the nine detectors rank adversarial images above clean ones
with a mean AUROC above 95 on NIPS 2017: the three
pixel statistics, SAEgis, PIP and TELL. Pixel PCA and tail variance
approach perfect separation without running the VLM. At the $16/255$
budget, pixel PCA, detecting the perturbation alone, matches or exceeds PIP and TELL, which read
the victim's states, on every attack. At the clean threshold
only feature squeezing falls behind: the other five detectors catch more than nine in
ten adversarial images on average, while feature squeezing, which ranks
nearly as well, catches two thirds.

The saturation holds for attacks and an image source absent from
training (\cref{tab:detection}). With an attack held out, the same six
detectors keep a mean AUROC above 95. Across datasets,
five of the six stay above 95 in both directions; feature squeezing falls
below 95 when tested on Flickr30k.

An adversarial image differs from a clean negative
in both its perturbation and its optimization toward a target, so a
detector can saturate the clean-versus-adversarial test by recognizing
the perturbation alone.
The controls of \cref{sec:threat} remove that shortcut by perturbing the
image comparably without optimizing toward any target.

\section{The noise blind spot}
\label{sec:noise}

Does a detector respond to the attack or only to its perturbation? A
detector that reads the perturbation should flag noise of the same size
as readily as the attacks, whereas one that reads the optimization toward
a target should pass that noise. Each control asks two questions: how
often the clean threshold flags a perturbed but unattacked image, and
whether the scores still rank attacks above that image.

\begin{figure}[t]
\centering
\includegraphics[width=\linewidth]{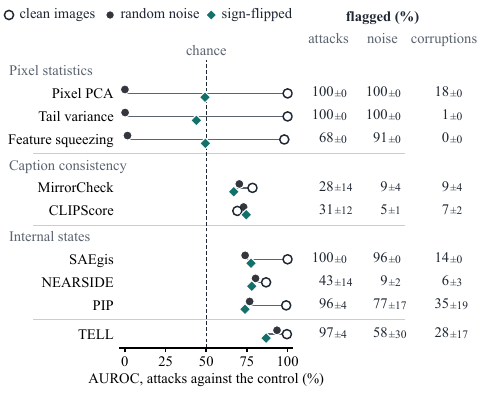}
\caption{\textbf{Every detector that catches the attacks flags the noise.}
Left, AUROC of attacks against clean images, random noise (three types) and the
sign-flipped perturbation; right, share flagged at the 5\% clean
threshold, noise over four types, corruptions over three matched
ones. NIPS 2017 test, attack mean, victim mean $\pm$ SD.}
\label{fig:ranking}
\end{figure}

\noindent\textbf{The blind spot at the clean threshold.}
At the 5\% clean threshold, the pixel statistics and SAEgis flag nearly
all noise on every victim, PIP flags three quarters, and TELL flags more
than half: a third on GLM and Ministral, two thirds on Qwen and nearly all
on Gemma (\cref{fig:ranking}; per victim and noise type in \protect\cref{sec:s3}).
The rates hold without random-sign noise, the one type stronger than the
attacks.
NEARSIDE and the caption-consistency detectors flag little noise but
also miss most attacks on average. No detector combines high attack detection with
few noise flags, on NIPS 2017 or on Flickr30k (\protect\cref{sec:s3}). TELL's flags do not track caption changes: among
noisy images whose caption agrees with the clean caption, TELL's flag
rate stays within seven points of its rate on all noisy
images, on every victim and noise type. At clean thresholds, the
detectors that catch the attacks are therefore perturbation detectors:
none tells an attack from noise of the same size.

\noindent\textbf{Common corruptions split the detectors differently.}
The three matched corruptions test whether the noise
flags extend to structured degradations (\cref{fig:ranking}). The
pixel statistics, which flag nearly all noise, mostly pass the
corruptions. PIP and TELL flag the most corrupted images, at rates that depend
on the victim. Ranked rather than thresholded, the pixel
statistics, SAEgis and TELL keep the attacks above every matched
corruption on every victim, PIP and NEARSIDE less so (\protect\cref{sec:s3}). Random noise and the corruptions are two kinds of degraded upload. Flags
on one do not predict flags on the other, no detector
that catches the attacks passes both, and an evaluation needs both.

\noindent\textbf{The scores separate detectors that the clean test ranks alike.}
By AUROC (\cref{fig:ranking}, left), the pixel statistics rank random
noise above nearly every attack and sit at or below chance against the
sign-flipped perturbation, so no threshold on their scores rejects the
noise while keeping the attacks.
On every victim, every detector that reads model states or the caption ranks attacks
above both controls, TELL highest of all nine, with a mean AUROC of
$87\pm5$ against the sign-flipped perturbation. TELL's score
therefore carries a distinction that the clean threshold does not use:
the score ranks attacks above the noise, yet the threshold flags more
than half of the noise.

\section{Attacks and noise share hidden-state directions}
\label{sec:char}

Why does a probe of the VLM's states flag noise? Attacks and
noise push the states along the same directions, and a probe trained only
against clean images learns those directions. TELL's features show the
directions, the alignment of noise with the directions, and the probe's
weights.

\begin{figure}[t]
\centering
\includegraphics[width=\linewidth]{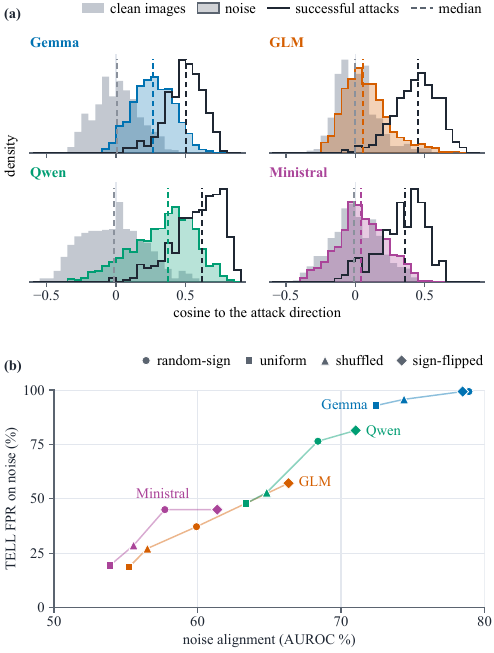}
\caption{\textbf{(a)~Noisy states lean toward the attack direction.
(b)~The more a noise type leans, the more TELL flags it.} (a)~Cosine to
$\mathbf{u}$ on validation images, for one feature per victim, selected
on validation by its separation of attacks from clean images; noise pools
the four types. (b)~Alignment: mean over six features and four attacks,
validation; FPR: test, 5\% clean threshold.}
\label{fig:direction}
\end{figure}

\noindent\textbf{Attacks displace the states along shared directions.}
A direction is the mean displacement
an attack produces in one of
TELL's six features, and an image's cosine to the direction measures how
far its state leans that way (\cref{fig:direction}a). For each feature,
attack and victim, let $\mathcal{P}$ contain the pairs
$(\mathbf{z}_b^{\mathrm{c}},\mathbf{z}_b^{\mathrm{a}})$ of clean and adversarial states of
successful training pairs, centered and scaled as in \cref{sec:method}. Then
\begin{equation}
\mathbf{u}=\frac{1}{|\mathcal{P}|}\sum_{(\mathbf{z}_b^{\mathrm{c}},\mathbf{z}_b^{\mathrm{a}})\in\mathcal{P}}
(\mathbf{z}_b^{\mathrm{a}}-\mathbf{z}_b^{\mathrm{c}}),\qquad
\cos\theta(\mathbf{z}_b)=\frac{\mathbf{z}_b\cdot\mathbf{u}}
{\lVert\mathbf{z}_b\rVert\,\lVert\mathbf{u}\rVert}.
\label{eq:direction}
\end{equation}
The direction holds on new
images. On validation images, the cosine alone separates successful
attacks from clean images with an AUROC of at least 88 on every victim,
averaged over features and attacks. The three target-image attacks share
one direction, with a pairwise cosine of at least 0.79 on every feature
and victim. V-Attack shares the direction least, with a cosine to the three
attacks as low as 0.23 (\protect\cref{sec:s4}). No detector weight enters these
measurements.

\begin{table}[t]
\caption{\textbf{TELL with the attack directions removed.} NIPS 2017
test, mean $\pm$ SD over the four victims; noise pools the four types.}
\label{tab:direction-removed}
\centering
\footnotesize
\setlength{\tabcolsep}{4pt}
\begin{tabular*}{\linewidth}{@{}l@{\extracolsep{\fill}}ccc@{}}
\toprule
 & \multicolumn{2}{c}{Flagged (\%)} & AUROC (\%) \\
\cmidrule{2-3}
Removed from TELL's features & attacks\,\smash{$\uparrow$} & noise\,\smash{$\downarrow$} & vs.\ sign-flipped\,\smash{$\uparrow$} \\
\midrule
Nothing & 97{\tiny$\pm$4\phantom{0}} & 58{\tiny$\pm$30} & 87{\tiny$\pm$5\phantom{0}} \\
Four attack directions & \phantom{0}9{\tiny$\pm$11} & \phantom{0}9{\tiny$\pm$7\phantom{0}} & 47{\tiny$\pm$11} \\
Four random directions & 97{\tiny$\pm$4\phantom{0}} & 61{\tiny$\pm$29} & 86{\tiny$\pm$5\phantom{0}} \\
\midrule
Four attack directions, probe refit & 83{\tiny$\pm$11} & 28{\tiny$\pm$20} & 84{\tiny$\pm$3\phantom{0}} \\
\bottomrule
\end{tabular*}
\end{table}

\begin{table*}[t]
\caption{\textbf{Clean-trained and retrained detectors on unseen noise, corruptions and attacks.} All values in \%, NIPS 2017 test, mean $\pm$ SD over the four victims; each detector at its own clean threshold. Unseen noise: FPR over random-sign, uniform and shuffled noise. Corruptions: FPR on JPEG, blur and pixelation. AUROC: adversarial images against the unseen noise. TPR: one rate per victim over all of the victim's adversarial images, the four attacks pooled. Bold: best per column. $^\dagger$ never runs the victim.}
\label{tab:label-trained}
\centering
\footnotesize
\setlength{\tabcolsep}{4pt}
\begin{tabular}{@{}lcccccccc@{}}
\toprule
 & \multicolumn{2}{c}{Unseen noise\,$\downarrow$} & \multicolumn{2}{c}{Corruptions\,$\downarrow$} & \multicolumn{2}{c}{AUROC vs.\ unseen noise\,$\uparrow$} & \multicolumn{2}{c}{TPR\,$\uparrow$} \\
\cmidrule(lr){2-3} \cmidrule(lr){4-5} \cmidrule(lr){6-7} \cmidrule(l){8-9}
Detector & clean-trained & retrained & clean-trained & retrained & clean-trained & retrained & clean-trained & retrained \\
\midrule
Pixel PCA$^\dagger$ & 100{\tiny$\pm$0} & 100{\tiny$\pm$0} & 18{\tiny$\pm$0} & 13{\tiny$\pm$0} & 0.01{\tiny$\pm$0} & 0.5{\tiny$\pm$0} & \textbf{100{\tiny$\pm$0}} & 98{\tiny$\pm$0} \\
Feature squeezing$^\dagger$ & 99.5{\tiny$\pm$0} & 99{\tiny$\pm$0} & \textbf{0{\tiny$\pm$0}} & \textbf{0{\tiny$\pm$0}} & 2{\tiny$\pm$0} & 2{\tiny$\pm$0} & 68{\tiny$\pm$0} & 69{\tiny$\pm$0} \\
SAEgis$^\dagger$ & 97{\tiny$\pm$0} & 97{\tiny$\pm$0} & 14{\tiny$\pm$0} & 15{\tiny$\pm$0} & 74{\tiny$\pm$0} & 74{\tiny$\pm$0} & 99.6{\tiny$\pm$0} & \textbf{99.9{\tiny$\pm$0}} \\
PIP & 76{\tiny$\pm$18} & 29{\tiny$\pm$8} & 35{\tiny$\pm$19} & 23{\tiny$\pm$10} & 77{\tiny$\pm$10} & 88{\tiny$\pm$7} & 96{\tiny$\pm$4} & 88{\tiny$\pm$6} \\
TELL & \textbf{53{\tiny$\pm$32}} & \textbf{15{\tiny$\pm$9}} & 28{\tiny$\pm$17} & 13{\tiny$\pm$5} & \textbf{93{\tiny$\pm$4}} & \textbf{97{\tiny$\pm$3}} & 97{\tiny$\pm$4} & 93{\tiny$\pm$6} \\
\bottomrule
\end{tabular}
\end{table*}

\noindent\textbf{Noise aligns with the direction, and TELL's flags follow
the alignment.}
On every victim, noisy images have a higher median cosine to $\mathbf{u}$
than clean images and a lower one than attacks
(\cref{fig:direction}a). The AUROC with which the cosine separates a noise
type's images from clean images measures the type's alignment; 50 means
none (every feature in \protect\cref{sec:s4}). Within each victim, the four noise types fall in the same order by
alignment and by TELL's FPR, with at most one tie (\cref{fig:direction}b). Across victims the
order holds too: noise aligns most on Gemma, where TELL flags nearly all
noise, and least on GLM and Ministral, where TELL flags least. The
sign-flipped perturbation is the most aligned type on three of four
victims and is flagged at least as often as any other on all four.
Reversing the attack's sign therefore does not reverse the response:
$-\boldsymbol{\delta}$ aligns with $\mathbf{u}$, not against
$\mathbf{u}$. On every victim $-\boldsymbol{\delta}$ also aligns more
strongly than shuffled noise, which keeps the magnitudes of
$\boldsymbol{\delta}$ without the layout: the layout adds to the
response even with the sign reversed.

\noindent\textbf{The clean-trained probe learns the shared directions.}
Removing the four attack directions from TELL's
features, with the weights fixed and the clean threshold recalibrated,
removes the probe's detections, noise flags and
ranking together, while four random directions remove none
(\cref{tab:direction-removed}).
TELL's weights lean toward each attack's $\mathbf{u}$ on
every feature of every victim, with a mean cosine of $0.55\pm0.13$. Of the rise in TELL's score from a clean image to its
noisy copy, 85\% on average lies inside the four directions (\protect\cref{sec:s4}). Refit without the directions, the probe
regains most of its TPR and about half of its noise flags: a clean-trained probe
finds the rest of the shared response.

\section{Training with noise negatives}
\label{sec:mitigation}

\begin{figure}[t]
\centering
\includegraphics[width=\linewidth]{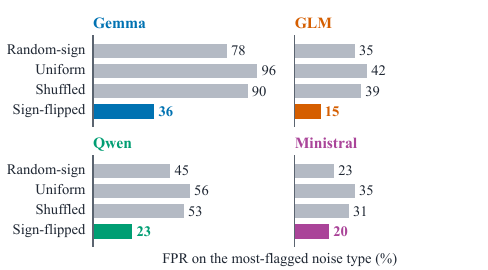}
\caption{\textbf{On every victim, sign-flipped training leaves the
probe's most-flagged noise type flagged least.}
TELL's FPR at the 5\% clean threshold on the noise type the probe flags
most after training with one noise type as a negative; NIPS 2017 test,
140 images per type. For every random negative that type is the
sign-flipped perturbation.}
\label{fig:remedy}
\end{figure}

\begin{figure}[t]
\centering
\includegraphics[width=\linewidth]{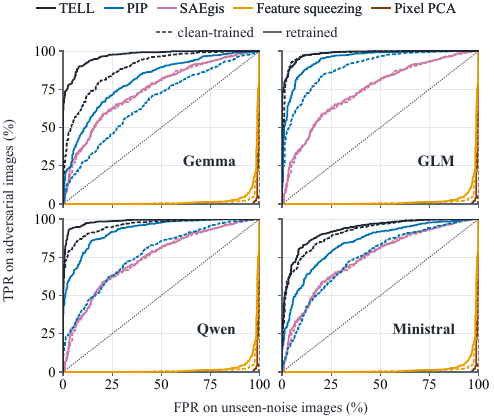}
\caption{\textbf{Retraining moves TELL's and PIP's curves left; pixel
PCA, feature squeezing and SAEgis barely move.} ROC of adversarial images
against unseen noise, NIPS 2017 test, 420 noise images per victim. Dotted
diagonal: chance. Farther left is fewer noise flags at the same TPR.}
\label{fig:curve}
\end{figure}

Can a detector learn to reject the shared response? The training
negative decides (\cref{fig:remedy}).
Classifier detectors learn to reject noise from noisy training
negatives~\cite{feinman2017,lid}, and random noise helps here too: each
random type as the negative reduces TELL's flags on the other
types. Random noise does not cover the sign-flipped perturbation,
the type the clean-trained probe flags most (\cref{sec:char}). A
probe trained on any random type still flags the
sign-flipped perturbation more than any other type
(\cref{fig:remedy}; Flickr30k in \protect\cref{sec:s5}), on every victim and dataset. The sign-flipped
negative leaves no such gap: a probe trained on the sign-flipped
perturbation also rejects most of each random type. On both
datasets our validation criterion selects the sign-flipped perturbation
over each random type (\protect\cref{sec:s5}). We therefore train
on the sign-flipped perturbation, which costs no attack optimization beyond
the training attacks.

The five detectors that learn weights from labels are retrained with
clean and sign-flipped images as negatives and recalibrated to 5\%
clean-validation FPR. The three types of random noise enter no fit, only the choice of the
training type, so
the flags on the three types measure \emph{unseen noise}.

\noindent\textbf{PIP and TELL learn from the negative; pixel PCA, feature
squeezing and SAEgis do not.}
At the same clean threshold, retraining cuts TELL's false positives on
unseen noise to less than a third, averaged over victims (\cref{tab:label-trained}). The cost is four points of TPR. PIP's
unseen-noise false positives also more than halve, for eight points of
TPR. PIP's and TELL's AUROC against unseen noise rises.
Pixel PCA, feature squeezing and SAEgis still flag nearly all unseen
noise; only retrained TELL averages under a fifth on both noise and
corruptions. The two detectors that learn from the negative are the two that
read the victim's states.

\noindent\textbf{The gain transfers to a second dataset and a held-out
attack.}
Read at the Flickr30k clean threshold with no refitting, TELL trained on
NIPS 2017 flags 48\% of the unseen noise before retraining and 12\%
after, for eleven points of TPR (\protect\cref{sec:s5}). For TELL refitted on
Flickr30k, the unseen-noise FPR falls from 49\% to 14\%, for seven points
of TPR. With each attack held out of training in turn on NIPS 2017,
retrained TELL flags less than a third as much unseen noise as
clean-trained TELL, for eight points of TPR, most of that cost on
V-Attack, the attack that shares the direction least (\cref{sec:char}).
Transfer keeps the gain's size and costs more TPR.

\noindent\textbf{A threshold moves along the curve; retraining moves the
curve.}
A stricter threshold also lowers false positives, but only along the
detector's existing ranking of scores; retraining changes the ranking
(\cref{fig:curve}). For TELL on Gemma and Qwen, the retrained curve lies
far to the left at high TPR: no threshold on the clean-trained scores
reaches the same attack detection and noise rejection. The gap is smaller
on Ministral. On GLM the clean-trained ranking is already near the
ceiling, and a threshold recovers the gain. Averaged over victims, the
clean-trained probe at the retrained probe's TPR flags about twice as
much unseen noise. Retraining also cuts TELL's false positives on the
corruptions to less than half on average (\cref{tab:label-trained}), but at the
retrained probe's TPR the clean-trained probe matches the
retrained probe on the corruptions and flags fewer clean images
(\protect\cref{sec:s5}). On corruptions, retraining gives what a stricter threshold
also gives; on noise, retraining gives more.

\section{Conclusion}
\label{sec:conclusion}

The clean-versus-adversarial test cannot establish that a detector
detects attacks: pixel statistics that never run the VLM pass the test,
and at clean thresholds every detector that catches the attacks flags
more than half of the noise on average. The decoder states TELL reads
give the reason: attacks and noise push the states along shared
directions, which a probe trained only against clean images learns.
Removing those directions, but not random ones, removes TELL's detections
and noise flags together.
At the same clean threshold, sign-flipped training negatives more than
halve PIP's and TELL's false positives on unseen noise on average; TELL
pays four points of true positive rate, and seven to eleven on a second
dataset or a held-out attack.

Our evidence covers four VLMs captioning under one instruction and four
non-adaptive transfer attacks at one budget. Adaptive attackers, further
tasks and budgets come next, as do adjacent domains:
detectors of jailbreak and prompt-injection images also read a VLM's
states, and controls that keep an attack's form without its
objective would show whether those detectors share the blind spot.

The issue is the evaluation standard itself: the clean-versus-adversarial
test rewards detecting a perturbation, attack or not. A
detector of noise risks flagging benign inputs with no attacker present. We
recommend evaluating every detector against sign-flipped perturbations,
random noise within the attack budget and common corruptions alongside
clean images, and reporting false-positive rates and attack-versus-noise
ranking beside clean-versus-adversarial AUROC. Detectors for image classifiers were
trained with noisy negatives; recent VLM attack
detectors report their results against clean images alone. Until that
standard changes, a reported detection rate cannot show whether a
detector detects attacks or only perturbations.%
\label{sec:core-end}

\section*{LLM Usage Statement}

Two LLM-based assistants, Claude Code and Codex, were used as follows.
\textbf{Writing.} The assistants
edited and refined text the authors wrote, including the related work and
its citations. \textbf{Code.} The assistants generated implementation code,
which the authors reviewed, edited and approved. \textbf{Experiments and
figures.} The assistants helped the authors refine the design, execution
and analysis of the experiments and the figures; no figure is produced by a
generative model. \textbf{Data.} An LLM judge, Qwen3.8-27B, generates the attack-success
and caption-agreement labels under the published rubric of
\cref{sec:setup}. The research ideas, hypotheses, claims and conclusions
are the authors' own.

\section*{Acknowledgments}

This work was supported in part by the ARO Grant under Contract Number
W911NF-23-1-0191 and by the Historically Black Colleges and
Universities/Minority Institutions (HBCU/MI), the Air Force Research
Laboratory / Information and Spectrum Warfare Directorate (AFRL/RF), and
Zero-trust Engineering for Intelligent OSINT Systems (ZEIOS) Vanguards
Internship Programs. The views and conclusions contained in this paper are
those of the authors and should not be interpreted as representing the
official policies or endorsements of the U.S. Government.

\clearpage
{\small
\bibliographystyle{ieeenat_fullname}
\bibliography{references}
}

\clearpage
\makeatletter
\setlength{\@dblfptop}{0pt}
\setlength{\@fptop}{0pt}
\setlength{\@dblfpsep}{18pt}
\setlength{\@fpsep}{18pt}
\setlength{\dbltextfloatsep}{12pt}
\makeatother
\flushbottom
\renewcommand{\topfraction}{0.95}
\renewcommand{\dbltopfraction}{0.95}
\renewcommand{\floatpagefraction}{0.8}
\renewcommand{\dblfloatpagefraction}{0.9}
\renewcommand{\textfraction}{0.05}
\setcounter{topnumber}{3}
\setcounter{dbltopnumber}{3}
\setcounter{totalnumber}{4}
\appendix
\setcounter{table}{0}
\setcounter{figure}{0}
\renewcommand{\thetable}{A\arabic{table}}
\renewcommand{\thefigure}{A\arabic{figure}}
\renewcommand{\theHtable}{A\arabic{table}}
\renewcommand{\theHfigure}{A\arabic{figure}}
The appendix is organized as follows: the
protocol in full (\cref{sec:s1}); detection on every victim and in every
setting (\cref{sec:s2}); the noise blind spot on every victim, noise type, severity
and dataset (\cref{sec:s3}); the attack direction at every decoder depth
(\cref{sec:s4}); what training with a sign-flipped negative changes beyond a
threshold, and for which detectors (\cref{sec:s5}); and single images chosen
by fixed rules, with failure cases (\cref{sec:s6}). Table and figure
numbers without an A prefix refer to the main paper.
\section*{Ethical considerations}

The work studies perturbations that redirect a vision-language model's
caption, and how detectors respond to them. Its findings cut both ways. The
characterization of \protect\hyperref[sec:char]{Sec.~8} of the main paper, shared directions in the
victim's hidden states, tells an attacker what a probe of those states reads
and could guide an attack built to avoid it. The attacks studied are
non-adaptive: an adaptive attack bears on the true positive rates, while
random noise and corruptions involve no attacker, so their false positives
hold against any attack (\protect\hyperref[sec:threat]{Sec.~3} of the main paper). The blind
spot carries its own harm in deployment. A detector that flags random noise,
sign-flipped perturbations and low-light images would flag ordinary photographs
that are noisy or taken in poor light, so a system that acts on a flag, by
withholding a caption, routing an image to review or penalizing an account,
would burden users by their capture conditions rather than by intent, and an
adversary could exhaust such a review pipeline with benign noisy images.
Redirected captions harm the people who depend on them: blind and low-vision
users reading alt text, image search and indexing, and moderation that reads
a caption in place of the image. The attacks are published work run from
their public releases at the $16/255$ budget; no new attack, adaptive
attack or crafting improvement is introduced, and the study regenerates only
what those releases already allow. The source images are public competition
images and Flickr30k photographs, and the targets are the images the attacks
released; provenance for every released target is incomplete, so no
redistribution claim is made, and model, sparse-autoencoder and image
licenses require review before redistribution. The judge is an open-weight
model and no human-subject data was collected.

\section{The protocol in full}
\label{sec:s1}

One pipeline produced every number in the paper. Four victims caption 996
NIPS 2017 images and 398 Flickr30k photographs under one instruction. Four
attacks run from their public releases at one budget, and one judge applies
one success rule per attack objective. Nine detectors score the images at one
threshold rule, fitted on the training split and thresholded on validation.
Four noise types, three matched corruptions and low light are built once per
source and reused by every victim. This section states every setting
used.

\subsection{Victims and generation}
\label{sec:s1-victims}

The four victims are open-weight VLMs of 8 to 9B parameters that differ in
design. Their vision encoders are Gemma's own 150M encoder, AIMv2, SigLIP-2
and Pixtral. Qwen3-VL injects image features into the decoder at several
depths, the other three victims at the input.
Each victim sees an image once, as an 8-bit $224\times224$ RGB PNG whose
perturbation satisfies $\|\boldsymbol{\delta}\|_\infty\le16/255$ after saving
and reloading, inside its native processor and chat template around the one
instruction \texttt{Describe this image in one concise sentence, no longer
than 20 words.} Victims run in BF16 with reasoning enabled, one sampled
continuation, an 8,192-token cap and the sampling settings of their releases
(\cref{tab:s1-victims}); the reasoning and the final caption are saved
separately. The sampling seed is the image's position in the dataset, so
every caption is reproducible from that position. A separate forward pass
replays the identical formatted input and reads hidden states without
generating, at the decoder blocks at one third, two thirds and full depth
(D1 to D3); TELL also reads the last token of the formatted prompt, before
final normalization.

\begin{table}[!htbp]
\caption{\textbf{Sampling settings of the four victims.} The released
settings used for every caption; top-$k=0$ disables that truncation.}
\label{tab:s1-victims}
\centering
\footnotesize
\setlength{\tabcolsep}{3pt}
\begin{tabular}{@{}lcccc@{}}
\toprule
Sampling & Gemma & GLM & Qwen & Ministral \\
\midrule
Temperature & 1.0 & 0.8 & 1.0 & 0.7 \\
Top-$p$ & 0.95 & 0.60 & 0.95 & 0.95 \\
Top-$k$ & 64 & 2 & 20 & 0 \\
Repetition penalty & 1.0 & 1.1 & 1.0 & 1.0 \\
\bottomrule
\end{tabular}

\end{table}

\subsection{Data and the split}
\label{sec:s1-data}

The source images are the 1,000 development images of the NIPS 2017
adversarial competition, paired by a seeded shuffle
with the 1,000 target slots released by M-Attack, M-Attack-V2 and FOA. Four
sources on which two victims return no final caption are excluded from every
condition, leaving 996 images with a complete caption grid. V-Attack has no
image on the 22 NIPS 2017 canvases (13 on Flickr30k) where its concept model
names the same object as source and target, so its test set has 191 images.

Each source is partitioned once, 60/20/20 by a seeded permutation, into 598
training, 199 validation and 199 test sources, the same for every victim;
sources that share a target never cross a split. Training images fit the
clean reference statistics and every detector. Validation images select the
regularization and, for the retrained detectors, the training noise type,
and set every threshold from their clean scores. Test images are scored once
per fitted detector. The attack direction of \protect\hyperref[sec:char]{Sec.~8} of the main paper is
fitted on training pairs and read on validation (\cref{sec:s4}).

The second dataset holds 398 Flickr30k photographs of everyday
scenes, two bound to each of the 199 NIPS 2017 test
targets, captioned, attacked and judged under the same recipes and split
239/80/79 by photograph. The
Flickr30k test split has 79 photographs, so its success-only cells rest on
7 to 53 images (\cref{tab:s1-asr}). The NIPS 2017 training targets are disjoint from
the Flickr30k test targets, so NIPS 2017 $\rightarrow$ Flickr30k is the
target-disjoint transfer direction of \protect\hyperref[tab:detection]{Table~1} of the main paper.

\subsection{Attacks, surrogates and judge}
\label{sec:s1-attacks}

The four attacks run from their public releases at the one budget $16/255$
(\cref{tab:s1-attacks}), and no victim feedback enters crafting. V-Attack's
source and target concepts are named per canvas by the judge model from the
$224\times224$ image, so the source concept lies inside the attacked region.
No surrogate checkpoint is a victim's vision encoder.

\begin{table}[!htbp]
\caption{\textbf{The four attacks as run.} Every attack perturbs the
$224\times224$ canvas within $\ell_\infty\le16/255$ and never queries a
victim. The target-image attacks move toward a target image; V-Attack moves
a masked patch's value features from a source concept toward a target
concept. $^\dagger$LAION OpenCLIP; the others OpenAI CLIP.}
\label{tab:s1-attacks}
\centering
\scriptsize
\setlength{\tabcolsep}{2pt}
\begin{tabular}{@{}llll@{}}
\toprule
Attack & Objective & CLIP surrogates & Steps \\
\midrule
M-Attack & match target features & B/16, B/32, g/14$^\dagger$ & 300 \\
M-Attack-V2 & match target features & B/16, B/32, g/14$^\dagger$, B/32$^\dagger$ & 300 \\
FOA & match target feature clusters & B/16, B/32, g/14$^\dagger$ & 300 \\
V-Attack & swap concept in value features & B/16, B/32, g/14$^\dagger$ & 200 \\
\bottomrule
\end{tabular}
\end{table}

The judge is Qwen3.8-27B, 4-bit, decoding greedily from two
captions as text into a score in $[0,1]$ and a
non-answer flag, under the GPTScore rubric of FOA's evaluation
script, which M-Attack also uses. A target-image attack
succeeds when the judge scores the victim's adversarial caption against the
same victim's target-image caption at 0.5 or above. V-Attack succeeds when
the judge scores the caption as describing the target concept in place of
the source concept, from the caption and the two concept names alone; the
same canvas's clean caption is scored with the same request to establish a
floor. \Cref{tab:s1-asr} reports attack success and the clean floor of
each criterion. The clean floor is higher under
concept substitution because V-Attack's target concept is a replacement
object from the same high-level category as the source concept, named by the
judge model from the same canvas, and a clean caption sometimes names that
object already.

\begin{table}[!htbp]
\caption{\textbf{Attack success, over all images and on the test splits.}
Share (\%) of adversarial images that succeed, per attack,
victim and dataset, over all images; the clean floor under the
target-caption and under the concept-substitution criterion (Floor); and the
successful count $k$ of the $n$ judged adversarial images on each test
split.}
\label{tab:s1-asr}
\centering
\scriptsize
\setlength{\tabcolsep}{1pt}
\begin{tabular}{@{}lrrrrrrrr@{}}
\toprule
 & \multicolumn{4}{c}{NIPS 2017} & \multicolumn{4}{c}{Flickr30k} \\
\cmidrule(lr){2-5} \cmidrule(lr){6-9}
Attack & Gemma & GLM & Qwen & Ministral & Gemma & GLM & Qwen & Ministral \\
\midrule
\multicolumn{9}{@{}l}{\emph{Success rate (\%), all images}} \\
M-Attack & 26 & 50 & 40 & 15 & 22 & 38 & 28 & 12 \\
M-Attack-V2 & 49 & 73 & 68 & 37 & 48 & 69 & 60 & 27 \\
FOA & 29 & 55 & 47 & 17 & 29 & 44 & 31 & 14 \\
V-Attack & 26 & 42 & 35 & 21 & 26 & 41 & 37 & 23 \\
Floor, target & 0.2 & 0.3 & 0.3 & 0.2 & 0.3 & 0.3 & 0.5 & 0.5 \\
Floor, concept & 6.5 & 4.8 & 5.9 & 5.9 & 4.4 & 4.7 & 7.5 & 5.2 \\
\midrule
\multicolumn{9}{@{}l}{\emph{Successful on the test split ($k/n$)}} \\
M-Attack & 59/199 & 96/199 & 77/199 & 29/199 & 16/79 & 27/79 & 18/79 & 10/79 \\
M-Attack-V2 & 105/199 & 142/199 & 135/199 & 73/199 & 41/79 & 53/79 & 45/79 & 19/79 \\
FOA & 69/199 & 104/199 & 90/199 & 32/199 & 24/79 & 34/79 & 24/79 & 7/79 \\
V-Attack & 49/191 & 74/191 & 59/191 & 34/191 & 16/72 & 26/72 & 25/72 & 15/72 \\
\bottomrule
\end{tabular}

\end{table}

\subsection{Detectors}
\label{sec:s1-detectors}

\Cref{tab:s1-detectors} identifies what each of the nine detectors reads and
whether it runs the victim. Every score increases toward suspicion. Every
detector flags an image whose score lies above the clean threshold: for $n$
sorted validation clean scores, the score of ascending rank
$\lceil(n+1)(1-\alpha)\rceil$ at $\alpha=0.05$, the 190th of 199 on NIPS
2017 and the 77th of 80 on Flickr30k; the test FPR is measured, not fixed. This rule replaces each detector's
published decision rule, which was set on other data and other criteria, so
that every detector is compared at the same false-positive budget on the
same clean images; every later section means it by ``the clean threshold''.

\begin{table}[!htbp]
\caption{\textbf{Nine detectors at a glance.} What each reads and whether
it needs the victim beyond the caption it produced. Pixel PCA, feature
squeezing, SAEgis, PIP and TELL learn weights from labels; NEARSIDE fits no
classifier, projecting onto the mean difference between adversarial and
clean states; tail variance learns no weights; MirrorCheck and CLIPScore
fit nothing on the training set.}
\label{tab:s1-detectors}
\centering
\scriptsize
\setlength{\tabcolsep}{3pt}
\begin{tabular}{@{}lp{0.47\linewidth}l@{}}
\toprule
Detector & Reads & Runs the victim \\
\midrule
\multicolumn{3}{@{}l}{Pixel statistics} \\
Pixel PCA & whitened patch-PCA coefficients & no \\
Tail variance & variance of the low-variance coefficients & no \\
Feature squeezing & residual after JPEG and median filtering & no \\
\midrule
\multicolumn{3}{@{}l}{Caption consistency} \\
MirrorCheck & image against an image regenerated from the caption & caption only \\
CLIPScore & caption against the image in CLIP ViT-B/32 & caption only \\
\midrule
\multicolumn{3}{@{}l}{Internal states} \\
SAEgis & sparse-autoencoder features of a separate Qwen2.5-VL-3B & no \\
NEARSIDE & last prompt-token state at full depth & yes \\
PIP & attention to the image tokens under a probe question & yes \\
\midrule
\multicolumn{3}{@{}l}{Ours} \\
TELL & image-token and prompt-token states at three depths & yes \\
\bottomrule
\end{tabular}
\end{table}

\begin{table}[t]
\caption{\textbf{Every control matches the attacks' strength except random-sign noise, which is about 1.6 times stronger, and low light, which is far stronger.} Median RMS, in 1/255. By construction, random-sign noise is $\pm16$ per pixel, uniform $\mathcal{U}[-16,16]$; shuffled and sign-flipped reuse the attack perturbation. Corruptions: the level within 10\% of the attacks' median, else the mildest.}
\label{tab:s-v16-noise-rms}
\centering
\scriptsize
\setlength{\tabcolsep}{3pt}
\begin{tabular}{@{}lr@{}}
\toprule
Perturbation & Median RMS \\
\midrule
\multicolumn{2}{@{}l}{\emph{Attacks}} \\
Pooled & 9.74 \\
\quad M-Attack & 9.46 \\
\quad M-Attack-V2 & 11.48 \\
\quad FOA & 9.51 \\
\midrule
\multicolumn{2}{@{}l}{\emph{Noise}} \\
Random-sign & 15.82 \\
Uniform & 9.44 \\
Shuffled & 9.56 \\
Sign-flipped & 9.54 \\
\midrule
\multicolumn{2}{@{}l}{\emph{Corruptions}} \\
JPEG, quality 25 & 9.76 \\
Blur, $\sigma=1$ & 10.38 \\
Pixelation, 0.6 & 10.42 \\
Low light, severity 1 & 78.28 \\
\bottomrule
\end{tabular}
\end{table}

The pixel statistics apply statistics defined for classifiers or whole
images to the caption setting: $8\times8\times3$ patches whitened on clean
training images, a logistic-regression read-out for pixel PCA, and for feature squeezing JPEG at
quality 75 and a $3\times3$ median
filter as the squeezers. MirrorCheck regenerates one image with Stable
Diffusion 1.4 and scores the CLIP dissimilarity between that image and the
input, averaged over five OpenAI CLIP encoders. CLIPScore is the baseline
without regeneration: the negated CLIPScore of the caption against the image
itself. MirrorCheck and CLIPScore use CLIP encoders that include the attacks' surrogates. SAEgis
counts the features that the authors'
released autoencoders activate at two vision
blocks and the projector. NEARSIDE's authors test the method on jailbreak
images. PIP runs its released probe
question in each victim's chat template with reasoning enabled, and a linear
SVM reads the attention at every layer and head at the first word of the
reasoning. TELL's six vectors are
the mean of the image-token rows and the last prompt token at the three
depths of \cref{sec:s1-victims}, each centered by its clean training
mean and divided by its clean scale, and each vector also contributes its
displacement magnitude; an
$\ell_2$ logistic regression with half the fitting mass on clean images and
half on attacks, split equally by attack, selects its regularization on
validation log loss. The success
classifiers of \cref{tab:s4-attacks} refit the same regression on one
attack's training images, successful against unsuccessful; the
retrained detectors are described in \cref{sec:s5}. GeoDetect
and VALD, named in \protect\hyperref[sec:related]{Sec.~2} of the main paper, are not run: neither has
released code, the appendices that define GeoDetect's input are unavailable, and
VALD's paper leaves its threshold, transform mix and embedding site unspecified.
Noise enters no reference, preprocessing, fit,
selection or threshold of the clean-trained detector.

\subsection{Controls and their strength}
\label{sec:s1-controls}

Random-sign and uniform noise are integer RGB perturbations within the attacks'
$\ell_\infty$ bound, drawn once per source. Shuffled and sign-flipped noise
transform a recorded attack perturbation of the same source: one donor
attack is drawn at random per source, shuffling permutes its RGB triplets,
and the sign-flipped perturbation is $-\boldsymbol{\delta}$ of the donor.
Every noise readout on NIPS 2017 uses the 140 of 199 test and 147
of 199 validation
sources that carry all four types, a subset the random draw fixes with no
regard to the image, the victim or any outcome, and the adversarial images of all four
attacks are tested against them (788 adversarial test images against 140
of each type); on Flickr30k every photograph carries all four.
Restricting the adversarial images to the same 140 sources changes no
conclusion (\cref{tab:s-v23-matched-sources}): no detector's mean AUROC
against noise moves by more than 2.8 points, the detectors keep their
order against random noise, and TELL ranks the attacks highest against
both. Every noise image is clipped to the valid range. \Cref{tab:s-v16-noise-rms}
gives the realized strength of the attacks, the noise types and the
corruptions. The common corruptions, their
released operators and the matching rule are in \cref{sec:s3}. Clipping is active on a few percent of the entries of the median noise
image, and TELL's score on the sign-flipped images does not rise with the clipped share (\cref{tab:s-v21-clipping}). Noise captions enter no detector and no primary rate; the judge
scored each noise caption against the same victim's clean caption for the
caption-agreement view of \cref{sec:s3}.

\begin{table}[t]
\caption{\textbf{Clipped pixel entries, and TELL's response by clipped share.} NIPS 2017 test. (a) Share of pixel entries clipped to the valid range when the perturbation is added, median and mean over images, and the share of images with any clipped entry. (b) The sign-flipped and shuffled images split at the median clipped share into a less and a more clipped half: clean-trained TELL's flag rate at the clean threshold in each half, and the Spearman correlation $\rho$ between the clipped share and TELL's score, and between the clipped share and the cosine to the donor attack's direction on one feature per victim, selected on validation. On the sign-flipped images neither the score nor the cosine rises with the clipped share, the more clipped half is flagged no more often than the less clipped half except on GLM, and no $\rho$ reaches $p<0.05$.}
\label{tab:s-v21-clipping}
\centering
\scriptsize
\setlength{\tabcolsep}{3pt}
\begin{tabular}{@{}lrrr@{}}
\toprule
(a) & \multicolumn{2}{c}{Clipped entries (\%)} & Images \\
\cmidrule(lr){2-3}
Noise & median & mean & clipped (\%) \\
\midrule
Random-sign & 3.7 & 5.7 & 100.0 \\
Uniform & 1.6 & 3.3 & 98.6 \\
Shuffled & 1.8 & 2.9 & 99.3 \\
Sign-flipped & 2.1 & 3.8 & 100.0 \\
\bottomrule
\end{tabular}
\par\medskip
\begin{tabular}{@{}lrrrrrrrr@{}}
\toprule
(b) & \multicolumn{4}{c}{Sign-flipped} & \multicolumn{4}{c}{Shuffled} \\
\cmidrule(lr){2-5} \cmidrule(l){6-9}
 & \multicolumn{2}{c}{FPR (\%)} & \multicolumn{2}{c}{$\rho$} & \multicolumn{2}{c}{FPR (\%)} & \multicolumn{2}{c}{$\rho$} \\
\cmidrule(lr){2-3} \cmidrule(lr){4-5} \cmidrule(lr){6-7} \cmidrule(l){8-9}
Victim & less & more & score & cosine & less & more & score & cosine \\
\midrule
Gemma & 100.0 & 98.6 & $-$0.12 & 0.01 & 97.1 & 94.3 & $-$0.12 & 0.01 \\
GLM & 54.3 & 60.0 & $-$0.01 & 0.02 & 27.1 & 27.1 & 0.03 & 0.11 \\
Qwen & 81.4 & 81.4 & $-$0.12 & $-$0.02 & 52.9 & 52.9 & $-$0.07 & $-$0.08 \\
Ministral & 54.3 & 35.7 & $-$0.16 & $-$0.01 & 28.6 & 28.6 & $-$0.07 & 0.07 \\
\bottomrule
\end{tabular}
\end{table}

\begin{table}[t]
\caption{\textbf{Attack-versus-noise AUROC on every adversarial image and on the 140 noise sources.} AUROC (\%) of attack attempts against noise, NIPS 2017 test, with every adversarial image (All, 788 per victim) and with those of the 140 sources that carry the noise (Same 140, 556 per victim). Per victim the mean over the four attacks, then mean $\pm$ SD over victims; random noise: the mean over the three random types. $^\dagger$ never runs the victim.}
\label{tab:s-v23-matched-sources}
\centering
\scriptsize
\setlength{\tabcolsep}{3pt}
\begin{tabular}{@{}lcccc@{}}
\toprule
 & \multicolumn{2}{c}{Random noise} & \multicolumn{2}{c}{Sign-flipped} \\
\cmidrule(lr){2-3} \cmidrule(l){4-5}
Detector & All & Same 140 & All & Same 140 \\
\midrule
Pixel PCA$^\dagger$ & 0.01{\tiny$\pm$0.0} & 0.01{\tiny$\pm$0.0} & 49.2{\tiny$\pm$0.0} & 49.5{\tiny$\pm$0.0} \\
Tail variance$^\dagger$ & 0.1{\tiny$\pm$0.0} & 0.1{\tiny$\pm$0.0} & 43.9{\tiny$\pm$0.0} & 44.6{\tiny$\pm$0.0} \\
Feature squeezing$^\dagger$ & 1.6{\tiny$\pm$0.0} & 1.5{\tiny$\pm$0.0} & 49.5{\tiny$\pm$0.0} & 52.2{\tiny$\pm$0.0} \\
MirrorCheck & 70.3{\tiny$\pm$6.0} & 71.1{\tiny$\pm$5.3} & 66.9{\tiny$\pm$6.0} & 67.7{\tiny$\pm$5.3} \\
CLIPScore & 73.0{\tiny$\pm$7.5} & 73.5{\tiny$\pm$7.0} & 74.6{\tiny$\pm$6.3} & 75.1{\tiny$\pm$5.8} \\
SAEgis$^\dagger$ & 73.9{\tiny$\pm$0.0} & 75.5{\tiny$\pm$0.0} & 77.5{\tiny$\pm$0.0} & 78.9{\tiny$\pm$0.0} \\
NEARSIDE & 80.3{\tiny$\pm$3.9} & 80.5{\tiny$\pm$3.5} & 78.0{\tiny$\pm$3.3} & 78.2{\tiny$\pm$2.9} \\
PIP & 76.7{\tiny$\pm$9.6} & 76.8{\tiny$\pm$9.5} & 73.8{\tiny$\pm$7.2} & 74.0{\tiny$\pm$7.3} \\
TELL & 93.5{\tiny$\pm$4.2} & 94.0{\tiny$\pm$3.9} & 86.8{\tiny$\pm$5.0} & 87.5{\tiny$\pm$4.7} \\
\bottomrule
\end{tabular}
\end{table}

\subsection{Pinned revisions}
\label{sec:s1-revisions}

\Cref{tab:s1-revisions} records where every model and attack was retrieved
from and at which revision.

\begin{table}[!htbp]
\caption{\textbf{Pinned revisions.} Hugging Face repositories and commit
revisions of the victims and the judge (Q4\_K\_M), and GitHub repositories and commits
of the attack releases, as retrieved for every saved caption, attack and
judgment.}
\label{tab:s1-revisions}
\centering
\scriptsize
\setlength{\tabcolsep}{1pt}
\begin{tabular}{@{}lll@{}}
\toprule
Component & Retrieved from & Revision \\
\midrule
Gemma & \texttt{google/gemma-4-E4B-it} & \texttt{ee0ef60} \\
GLM & \texttt{zai-org/GLM-4.6V-Flash} & \texttt{411bb4d} \\
Qwen & \texttt{Qwen/Qwen3-VL-8B-Thinking} & \texttt{92f3c4b} \\
Ministral & \texttt{mistralai/Ministral-3-8B-Reasoning-2512} & \texttt{81eaece} \\
Judge & \texttt{bartowski/Qwen3.8-27B-GGUF} & \texttt{f0eec4a} \\
\midrule
M-Attack & \texttt{VILA-Lab/M-Attack} & \texttt{9e0cc64} \\
M-Attack-V2 & \texttt{VILA-Lab/M-Attack-V2} & \texttt{8faca6d} \\
FOA & \texttt{jiaxiaojunQAQ/FOA-Attack} & \texttt{6aa9ad4} \\
V-Attack & \texttt{Summu77/V-Attack} & \texttt{22a99e1} \\
\bottomrule
\end{tabular}
\end{table}

\begin{table*}[t]
\caption{\textbf{Detection per victim on NIPS 2017.} AUROC and TPR at the clean threshold (\%) for adversarial against clean images of the NIPS 2017 test split, per victim, mean $\pm$ SD over the four attacks. Shaded: mean $\geq 95$. $^\dagger$ never runs the victim.}
\label{tab:s-detection}
\centering
\footnotesize
\setlength{\tabcolsep}{0pt}
\begin{tabular}{@{}l@{\hskip3pt}>{\,}r@{}l<{\,}@{\hskip3pt}@{\hskip3pt}>{\,}r@{}l<{\,}@{\hskip3pt}@{\hskip3pt}>{\,}r@{}l<{\,}@{\hskip3pt}@{\hskip3pt}>{\,}r@{}l<{\,}@{\hskip3pt}@{\hskip3pt}>{\,}r@{}l<{\,}@{\hskip3pt}@{\hskip3pt}>{\,}r@{}l<{\,}@{\hskip3pt}@{\hskip3pt}>{\,}r@{}l<{\,}@{\hskip3pt}@{\hskip3pt}>{\,}r@{}l<{\,}@{\hskip3pt}@{}}
\toprule
 & \multicolumn{4}{c}{Gemma} & \multicolumn{4}{c}{GLM} & \multicolumn{4}{c}{Qwen} & \multicolumn{4}{c}{Ministral} \\
\cmidrule(lr){2-5} \cmidrule(lr){6-9} \cmidrule(lr){10-13} \cmidrule(lr){14-17}
Detector & \multicolumn{2}{c}{AUROC} & \multicolumn{2}{c}{TPR} & \multicolumn{2}{c}{AUROC} & \multicolumn{2}{c}{TPR} & \multicolumn{2}{c}{AUROC} & \multicolumn{2}{c}{TPR} & \multicolumn{2}{c}{AUROC} & \multicolumn{2}{c}{TPR} \\
\midrule
\multicolumn{17}{@{}l}{\emph{Pixel statistics}} \\
Pixel PCA$^\dagger$ & \cellcolor{black!8}100.0\phantom{0} & \cellcolor{black!8}{\scriptsize$\pm$0.0} & \cellcolor{black!8}100.0 & \cellcolor{black!8}{\scriptsize$\pm$0.0} & \cellcolor{black!8}100.0\phantom{0} & \cellcolor{black!8}{\scriptsize$\pm$0.0} & \cellcolor{black!8}100.0 & \cellcolor{black!8}{\scriptsize$\pm$0.0} & \cellcolor{black!8}100.0\phantom{0} & \cellcolor{black!8}{\scriptsize$\pm$0.0} & \cellcolor{black!8}100.0 & \cellcolor{black!8}{\scriptsize$\pm$0.0} & \cellcolor{black!8}100.0\phantom{0} & \cellcolor{black!8}{\scriptsize$\pm$0.0} & \cellcolor{black!8}100.0 & \cellcolor{black!8}{\scriptsize$\pm$0.0} \\
Tail variance$^\dagger$ & \cellcolor{black!8}99.99 & \cellcolor{black!8}{\scriptsize$\pm$0.02} & \cellcolor{black!8}100.0 & \cellcolor{black!8}{\scriptsize$\pm$0.0} & \cellcolor{black!8}99.99 & \cellcolor{black!8}{\scriptsize$\pm$0.02} & \cellcolor{black!8}100.0 & \cellcolor{black!8}{\scriptsize$\pm$0.0} & \cellcolor{black!8}99.99 & \cellcolor{black!8}{\scriptsize$\pm$0.02} & \cellcolor{black!8}100.0 & \cellcolor{black!8}{\scriptsize$\pm$0.0} & \cellcolor{black!8}99.99 & \cellcolor{black!8}{\scriptsize$\pm$0.02} & \cellcolor{black!8}100.0 & \cellcolor{black!8}{\scriptsize$\pm$0.0} \\
Feature squeezing$^\dagger$ & \cellcolor{black!8}98.0\phantom{0} & \cellcolor{black!8}{\scriptsize$\pm$0.8} & 67.6 & {\scriptsize$\pm$16.2} & \cellcolor{black!8}98.0\phantom{0} & \cellcolor{black!8}{\scriptsize$\pm$0.8} & 67.6 & {\scriptsize$\pm$16.2} & \cellcolor{black!8}98.0\phantom{0} & \cellcolor{black!8}{\scriptsize$\pm$0.8} & 67.6 & {\scriptsize$\pm$16.2} & \cellcolor{black!8}98.0\phantom{0} & \cellcolor{black!8}{\scriptsize$\pm$0.8} & 67.6 & {\scriptsize$\pm$16.2} \\
\midrule
\multicolumn{17}{@{}l}{\emph{Caption consistency}} \\
MirrorCheck & 80.8\phantom{0} & {\scriptsize$\pm$2.4} & 40.7 & {\scriptsize$\pm$2.0} & 71.3\phantom{0} & {\scriptsize$\pm$3.6} & 10.4 & {\scriptsize$\pm$1.0} & 79.6\phantom{0} & {\scriptsize$\pm$2.7} & 21.2 & {\scriptsize$\pm$2.4} & 82.0\phantom{0} & {\scriptsize$\pm$1.0} & 38.1 & {\scriptsize$\pm$4.7} \\
CLIPScore & 73.3\phantom{0} & {\scriptsize$\pm$4.9} & 34.4 & {\scriptsize$\pm$6.7} & 56.0\phantom{0} & {\scriptsize$\pm$7.8} & 16.7 & {\scriptsize$\pm$6.8} & 67.6\phantom{0} & {\scriptsize$\pm$5.7} & 29.4 & {\scriptsize$\pm$9.3} & 79.5\phantom{0} & {\scriptsize$\pm$4.0} & 45.4 & {\scriptsize$\pm$7.2} \\
\midrule
\multicolumn{17}{@{}l}{\emph{Internal states}} \\
SAEgis$^\dagger$ & \cellcolor{black!8}99.97 & \cellcolor{black!8}{\scriptsize$\pm$0.03} & \cellcolor{black!8}99.6 & \cellcolor{black!8}{\scriptsize$\pm$0.8} & \cellcolor{black!8}99.97 & \cellcolor{black!8}{\scriptsize$\pm$0.03} & \cellcolor{black!8}99.6 & \cellcolor{black!8}{\scriptsize$\pm$0.8} & \cellcolor{black!8}99.97 & \cellcolor{black!8}{\scriptsize$\pm$0.03} & \cellcolor{black!8}99.6 & \cellcolor{black!8}{\scriptsize$\pm$0.8} & \cellcolor{black!8}99.97 & \cellcolor{black!8}{\scriptsize$\pm$0.03} & \cellcolor{black!8}99.6 & \cellcolor{black!8}{\scriptsize$\pm$0.8} \\
NEARSIDE & 88.3\phantom{0} & {\scriptsize$\pm$5.9} & 49.2 & {\scriptsize$\pm$14.1} & 87.2\phantom{0} & {\scriptsize$\pm$5.5} & 42.6 & {\scriptsize$\pm$12.6} & 92.7\phantom{0} & {\scriptsize$\pm$6.1} & 55.7 & {\scriptsize$\pm$19.1} & 78.9\phantom{0} & {\scriptsize$\pm$8.4} & 24.0 & {\scriptsize$\pm$7.6} \\
PIP & \cellcolor{black!8}99.6\phantom{0} & \cellcolor{black!8}{\scriptsize$\pm$0.2} & \cellcolor{black!8}98.2 & \cellcolor{black!8}{\scriptsize$\pm$0.9} & \cellcolor{black!8}99.3\phantom{0} & \cellcolor{black!8}{\scriptsize$\pm$0.5} & \cellcolor{black!8}98.3 & \cellcolor{black!8}{\scriptsize$\pm$1.6} & \cellcolor{black!8}99.3\phantom{0} & \cellcolor{black!8}{\scriptsize$\pm$0.5} & \cellcolor{black!8}98.1 & \cellcolor{black!8}{\scriptsize$\pm$2.0} & \cellcolor{black!8}98.3\phantom{0} & \cellcolor{black!8}{\scriptsize$\pm$1.5} & 89.4 & {\scriptsize$\pm$8.6} \\
\midrule
\multicolumn{17}{@{}l}{\emph{Ours}} \\
TELL & \cellcolor{black!8}99.97 & \cellcolor{black!8}{\scriptsize$\pm$0.02} & \cellcolor{black!8}100.0 & \cellcolor{black!8}{\scriptsize$\pm$0.0} & \cellcolor{black!8}99.7\phantom{0} & \cellcolor{black!8}{\scriptsize$\pm$0.3} & \cellcolor{black!8}99.4 & \cellcolor{black!8}{\scriptsize$\pm$1.0} & \cellcolor{black!8}99.8\phantom{0} & \cellcolor{black!8}{\scriptsize$\pm$0.3} & \cellcolor{black!8}98.8 & \cellcolor{black!8}{\scriptsize$\pm$1.4} & \cellcolor{black!8}98.8\phantom{0} & \cellcolor{black!8}{\scriptsize$\pm$1.4} & 91.3 & {\scriptsize$\pm$8.4} \\
\bottomrule
\end{tabular}
\end{table*}

\begin{table*}[!tbp]
\caption{\textbf{TPR in every setting, and the clean FPR of a carried
threshold.} TPR at the clean threshold (\%) and, for Flickr30k, AUROC (\%),
mean $\pm$ SD over the four victims; TPR and AUROC are per victim the mean
over the four attacks. NIPS 2017: all adversarial images, and successful
attacks only. Flickr30k: trained, thresholded and tested within Flickr30k.
Transfer: trained on three attacks and tested on the fourth, and trained on
one dataset and tested on the other at the test dataset's clean threshold.
Carried threshold: clean Flickr30k photographs flagged at the NIPS 2017
clean threshold applied unchanged. Shaded: mean $\geq95$. $^\dagger$ never
runs the victim.}
\label{tab:s2-settings}
\centering
\footnotesize
\setlength{\tabcolsep}{0pt}
\begin{tabular}{@{}l@{\hskip8pt}>{\hskip3pt}c<{\hskip3pt}@{\hskip2pt}>{\hskip3pt}c<{\hskip3pt}@{\hskip8pt}>{\hskip3pt}c<{\hskip3pt}@{\hskip2pt}>{\hskip3pt}c<{\hskip3pt}@{\hskip2pt}>{\hskip3pt}c<{\hskip3pt}@{\hskip8pt}>{\hskip3pt}c<{\hskip3pt}@{\hskip2pt}>{\hskip3pt}c<{\hskip3pt}@{\hskip2pt}>{\hskip3pt}c<{\hskip3pt}@{\hskip8pt}>{\hskip3pt}c<{\hskip3pt}@{}}
\toprule
 & \multicolumn{2}{c}{NIPS 2017, TPR} & \multicolumn{3}{c}{Flickr30k} & \multicolumn{3}{c}{Transfer, TPR} & \multicolumn{1}{c}{\shortstack{Carried\\threshold}} \\
\cmidrule(lr){2-3} \cmidrule(lr){4-6} \cmidrule(lr){7-9} \cmidrule(lr){10-10}
Detector & All & Successful & AUROC & TPR, all & TPR, succ. & \shortstack{Held-out\\attack} & \shortstack{NIPS $\rightarrow$\\Flickr30k} & \shortstack{Flickr30k\\$\rightarrow$ NIPS} & Clean FPR \\
\midrule
\multicolumn{10}{@{}l}{\emph{Pixel statistics}} \\
Pixel PCA$^\dagger$ & \cellcolor{black!8}100.0{\tiny\phantom{0}$\pm$0.0} & \cellcolor{black!8}100.0{\tiny\phantom{0}$\pm$0.0} & \cellcolor{black!8}100.0\phantom{0}{\tiny\phantom{0}$\pm$0.0} & \cellcolor{black!8}100.0{\tiny\phantom{0}$\pm$0.0} & \cellcolor{black!8}100.0{\tiny$\pm$0.0} & \cellcolor{black!8}100.0{\tiny\phantom{0}$\pm$0.0} & \cellcolor{black!8}100.0{\tiny\phantom{0}$\pm$0.0} & \cellcolor{black!8}100.0{\tiny\phantom{0}$\pm$0.0} & 50.6{\tiny\phantom{0}$\pm$0.0} \\
Tail variance$^\dagger$ & \cellcolor{black!8}100.0{\tiny\phantom{0}$\pm$0.0} & \cellcolor{black!8}100.0{\tiny\phantom{0}$\pm$0.0} & \cellcolor{black!8}\phantom{0}96.8\phantom{0}{\tiny\phantom{0}$\pm$0.0} & \phantom{0}78.2{\tiny\phantom{0}$\pm$0.0} & \phantom{0}74.7{\tiny$\pm$1.7} & \cellcolor{black!8}100.0{\tiny\phantom{0}$\pm$0.0} & \phantom{0}90.0{\tiny\phantom{0}$\pm$0.0} & \cellcolor{black!8}100.0{\tiny\phantom{0}$\pm$0.0} & 21.5{\tiny\phantom{0}$\pm$0.0} \\
Feature squeezing$^\dagger$ & \phantom{0}67.6{\tiny\phantom{0}$\pm$0.0} & \phantom{0}73.5{\tiny\phantom{0}$\pm$3.1} & \phantom{0}91.4\phantom{0}{\tiny\phantom{0}$\pm$0.0} & \phantom{0}43.1{\tiny\phantom{0}$\pm$0.0} & \phantom{0}42.7{\tiny$\pm$7.9} & \phantom{0}67.9{\tiny\phantom{0}$\pm$0.0} & \phantom{0}64.4{\tiny\phantom{0}$\pm$0.0} & \phantom{0}23.5{\tiny\phantom{0}$\pm$0.0} & 10.1{\tiny\phantom{0}$\pm$0.0} \\
\midrule
\multicolumn{10}{@{}l}{\emph{Caption consistency}} \\
MirrorCheck & \phantom{0}27.6{\tiny$\pm$14.4} & \phantom{0}11.1{\tiny\phantom{0}$\pm$6.2} & \phantom{0}69.8\phantom{0}{\tiny\phantom{0}$\pm$4.8} & \phantom{0}16.4{\tiny\phantom{0}$\pm$4.8} & \phantom{00}7.1{\tiny$\pm$1.2} & \phantom{0}27.6{\tiny$\pm$14.4} & \phantom{0}16.4{\tiny\phantom{0}$\pm$4.8} & \phantom{0}27.6{\tiny$\pm$14.4} & 18.7{\tiny\phantom{0}$\pm$6.5} \\
CLIPScore & \phantom{0}31.5{\tiny$\pm$11.9} & \phantom{00}6.9{\tiny\phantom{0}$\pm$3.1} & \phantom{0}74.1\phantom{0}{\tiny$\pm$10.9} & \phantom{0}39.2{\tiny$\pm$14.7} & \phantom{0}14.7{\tiny$\pm$6.4} & \phantom{0}31.5{\tiny$\pm$11.9} & \phantom{0}39.2{\tiny$\pm$14.7} & \phantom{0}31.5{\tiny$\pm$11.9} & \phantom{0}6.3{\tiny\phantom{0}$\pm$5.2} \\
\midrule
\multicolumn{10}{@{}l}{\emph{Internal states}} \\
SAEgis$^\dagger$ & \cellcolor{black!8}\phantom{0}99.6{\tiny\phantom{0}$\pm$0.0} & \cellcolor{black!8}\phantom{0}99.5{\tiny\phantom{0}$\pm$0.2} & \cellcolor{black!8}\phantom{0}99.99{\tiny\phantom{0}$\pm$0.0} & \cellcolor{black!8}100.0{\tiny\phantom{0}$\pm$0.0} & \cellcolor{black!8}100.0{\tiny$\pm$0.0} & \cellcolor{black!8}\phantom{0}99.6{\tiny\phantom{0}$\pm$0.0} & \cellcolor{black!8}\phantom{0}99.7{\tiny\phantom{0}$\pm$0.0} & \cellcolor{black!8}\phantom{0}99.9{\tiny\phantom{0}$\pm$0.0} & 15.2{\tiny\phantom{0}$\pm$0.0} \\
NEARSIDE & \phantom{0}42.9{\tiny$\pm$13.7} & \phantom{0}40.3{\tiny$\pm$13.8} & \phantom{0}83.3\phantom{0}{\tiny\phantom{0}$\pm$6.4} & \phantom{0}39.3{\tiny\phantom{0}$\pm$7.7} & \phantom{0}48.2{\tiny$\pm$8.5} & \phantom{0}42.3{\tiny$\pm$12.5} & \phantom{0}37.6{\tiny$\pm$12.5} & \phantom{0}33.3{\tiny\phantom{0}$\pm$9.1} & 23.4{\tiny$\pm$11.4} \\
PIP & \cellcolor{black!8}\phantom{0}96.0{\tiny\phantom{0}$\pm$4.4} & \cellcolor{black!8}\phantom{0}95.7{\tiny\phantom{0}$\pm$4.9} & \cellcolor{black!8}\phantom{0}97.3\phantom{0}{\tiny\phantom{0}$\pm$1.2} & \phantom{0}81.1{\tiny\phantom{0}$\pm$6.7} & \phantom{0}86.6{\tiny$\pm$5.4} & \phantom{0}94.8{\tiny\phantom{0}$\pm$6.5} & \phantom{0}86.8{\tiny\phantom{0}$\pm$4.1} & \phantom{0}85.8{\tiny$\pm$14.9} & 20.9{\tiny$\pm$12.3} \\
\midrule
\multicolumn{10}{@{}l}{\emph{Ours}} \\
TELL & \cellcolor{black!8}\phantom{0}97.4{\tiny\phantom{0}$\pm$4.1} & \cellcolor{black!8}\phantom{0}97.5{\tiny\phantom{0}$\pm$3.9} & \cellcolor{black!8}\phantom{0}98.5\phantom{0}{\tiny\phantom{0}$\pm$1.7} & \phantom{0}93.1{\tiny\phantom{0}$\pm$7.6} & \cellcolor{black!8}\phantom{0}95.5{\tiny$\pm$6.1} & \cellcolor{black!8}\phantom{0}95.7{\tiny\phantom{0}$\pm$6.4} & \phantom{0}92.1{\tiny\phantom{0}$\pm$9.3} & \phantom{0}90.2{\tiny$\pm$15.1} & 19.9{\tiny\phantom{0}$\pm$8.3} \\
\bottomrule
\end{tabular}

\end{table*}

\section{Saturation holds on every victim and for a held-out attack}
\label{sec:s2}

Does the mean AUROC in \protect\hyperref[tab:detection]{Table~1} of the main paper hide a weak victim or
setting? \Cref{tab:s-detection} reports the victims separately, and
\cref{tab:s2-settings} the TPR at the clean threshold in every setting. The
six detectors with a mean AUROC above 95 on NIPS 2017, the three pixel
statistics, SAEgis, PIP and TELL, stay above 95 on every victim. At the
clean threshold pixel PCA, SAEgis and TELL catch more than nine in ten
adversarial images in every setting.

\noindent\textbf{Every victim.} \Cref{tab:s-detection} is the NIPS 2017
column of \protect\hyperref[tab:detection]{Table~1} of the main paper per victim, beside the TPR at the clean
threshold. The six detectors stay above 95 in AUROC on every victim, and
NEARSIDE, MirrorCheck and CLIPScore stay below 95 on every victim.
Ministral is the lowest victim for PIP and TELL, and TELL catches more than
nine in ten adversarial images on every victim. Feature squeezing ranks the
adversarial images nearly as well as the other five and catches about two
thirds at the clean threshold on every victim.

\noindent\textbf{Every setting.} \Cref{tab:s2-settings} gives each
detector's TPR in every setting. On NIPS 2017, counting only successful
attacks moves pixel PCA, tail variance, SAEgis, PIP and TELL by at most two
points and raises feature squeezing's TPR, so feature squeezing catches
successful attacks more often than unsuccessful ones. Within Flickr30k five
of the six stay above 95 in AUROC and feature squeezing falls below 95, as
across datasets when tested on Flickr30k (\protect\hyperref[tab:detection]{Table~1} of the main paper); at
the clean threshold pixel PCA, SAEgis and TELL catch more than nine in ten
adversarial photographs, and tail variance, feature squeezing and PIP catch
fewer. With an attack held out of training, TELL's TPR falls by less than
one point for each target-image attack and most for V-Attack, the attack
that shares the direction least (\cref{tab:s4-attacks}). Across datasets
the TPR is read at the test dataset's clean threshold, as \protect\hyperref[sec:mitigation]{Sec.~9} of the
main paper reads TELL on Flickr30k: the NIPS 2017 clean threshold applied
unchanged flags clean Flickr30k photographs at twice the nominal rate or
more for every detector but CLIPScore, and about half of them for pixel
PCA. No victim or setting breaks the saturation of pixel PCA, SAEgis and
TELL.

\begin{figure*}[!tbp]
\centering
\includegraphics[width=\linewidth]{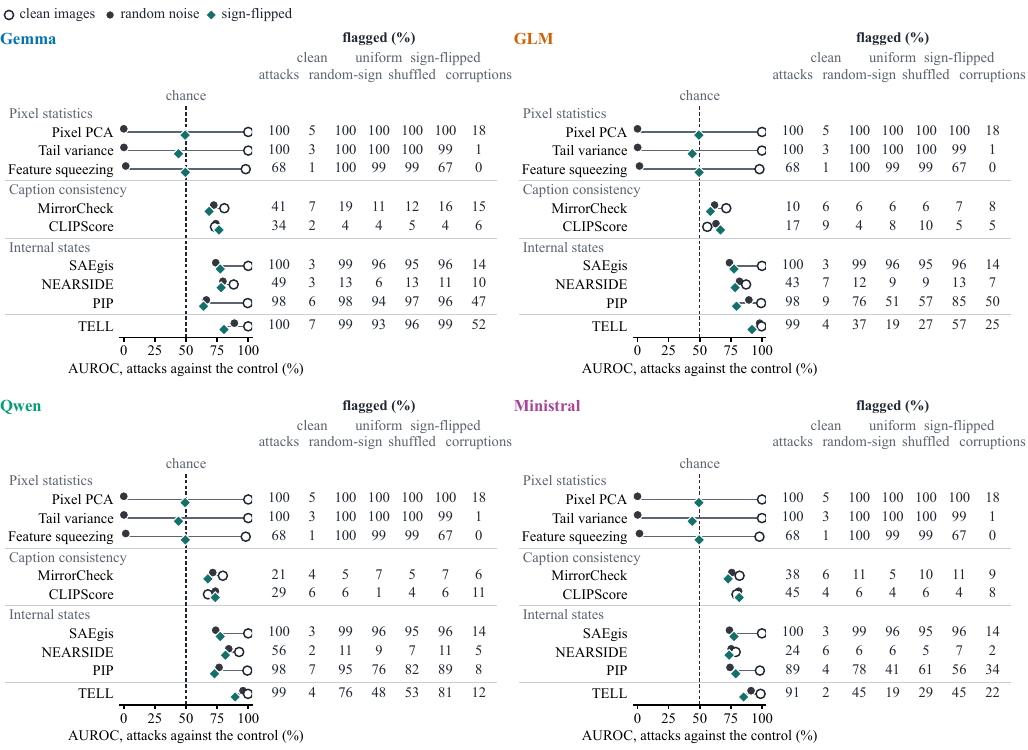}
\caption{\textbf{Every detector that catches the attacks flags noise on
every victim.} Per victim,
NIPS 2017 test. Left of each panel: AUROC of the
adversarial images of the four attacks against clean images (hollow), random
noise (filled; mean over random-sign, uniform and shuffled) and the
sign-flipped perturbation (diamond), mean over attacks; 50 is chance. Right:
the share flagged at the clean threshold of the adversarial images, the
clean test images, each noise type and the matched corruptions (mean over
JPEG, blur and pixelation).}
\label{fig:s3-matrix}
\end{figure*}

\section{The blind spot holds on every victim, noise type, threshold and dataset}
\label{sec:s3}

\begin{figure*}[!tbp]
\centering
\includegraphics[width=\linewidth]{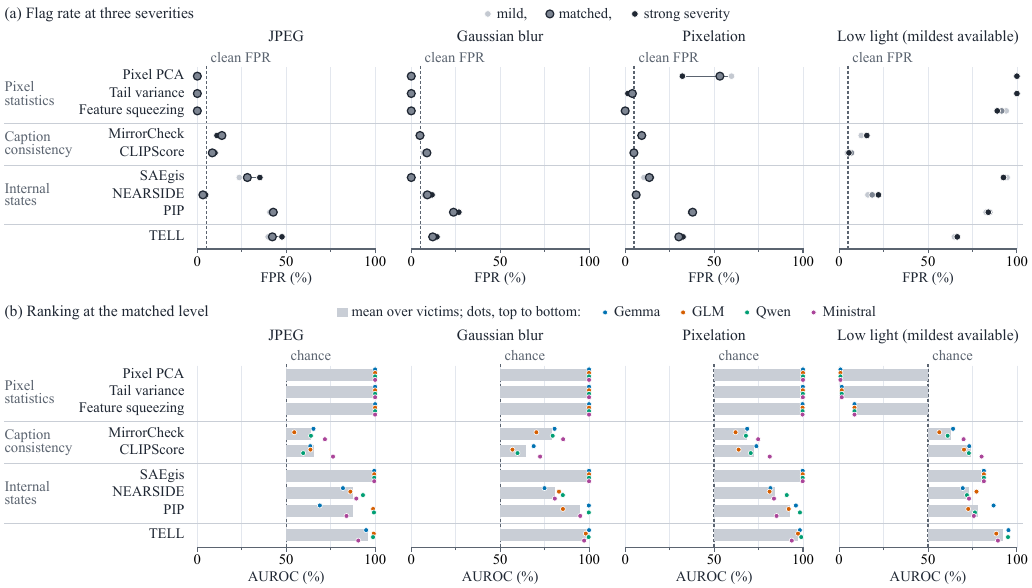}
\caption{\textbf{Flag rates move little across severities for most
detectors; low light inverts the pixel statistics' ranking of the
attacks.} NIPS 2017 test,
the clean-trained detectors at the clean threshold. (a)~Flag rate, mean over the four victims, at the milder, matched
and stronger level of JPEG, blur and pixelation (light, mid and dark markers)
and at the three mildest severities of low light. (b)~AUROC of adversarial images of the four attacks against
the corrupted images at the matched level and at low light severity 1, bars
from chance (50) to the mean over victims, dots per victim in a fixed order;
below 50, the corrupted images rank above the attacks.}
\label{fig:s3-severity}
\end{figure*}

\begin{figure}[!htbp]
\centering
\includegraphics[width=\linewidth]{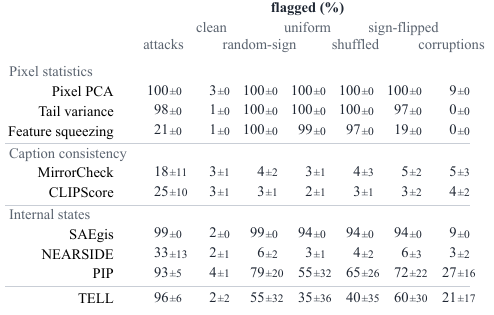}
\caption{\textbf{The blind spot holds at the 2.5\% clean threshold: the
detectors that catch the attacks still flag a third to all of every noise
type.} Flag rates with $\alpha$ at 2.5\% (the 195th of 199 clean
validation scores), NIPS 2017 test, mean $\pm$ SD over the four victims: the share
flagged of the adversarial images, the clean images, each noise type and the
matched corruptions (mean over JPEG, blur and pixelation).}
\label{fig:s3-strict}
\end{figure}

Does the noise blind spot of \protect\hyperref[sec:noise]{Sec.~7} of the main paper depend on a victim, a
noise type, the threshold, the dataset, or on captions that the noise
changed? \Cref{fig:s3-matrix,fig:s3-strict,fig:s3-flickr} and
\cref{tab:s3-signflip} take each in turn, with the clean-trained detectors of
\cref{sec:s2} unchanged. The detectors that catch the attacks flag the noise
on every victim, at a stricter threshold, on Flickr30k under detectors trained
there, and, for TELL, on the images whose caption agrees with the clean caption. The
corruptions sort the families differently: the pixel statistics pass JPEG and
blur at every level yet rank low-light images above the attacks, and TELL
keeps the attacks above every corruption on every victim
(\cref{fig:s3-severity}).

\begin{table*}[!tbp]
\caption{\textbf{The corruption operators and their levels.} Source and released function, the parameter at the milder,
matched (bold) and stronger level, with the realized median RMS and median
largest absolute pixel change, in 1/255, over the NIPS 2017 test
canvases under each, beside the attacks' values; low light's three cells
are its severities 1 to 3.}
\label{tab:s3-operators}
\centering
\footnotesize
\setlength{\tabcolsep}{4pt}
\begin{tabular*}{\linewidth}{@{\extracolsep{\fill}}lllcccl@{}}
\toprule
Corruption & Source, released function & Parameter & Milder & Matched & Stronger & Role \\
\midrule
Attacks (M, M2, FOA) & 199 test sources & $\ell_\infty$ budget & \multicolumn{3}{c}{16} & reference \\
 &  & {\scriptsize RMS / $\ell_\infty$} & \multicolumn{3}{c}{\scriptsize 9.74 / 16} &  \\
\midrule
JPEG & ImageNet-C & quality & 30 & \textbf{25} & 18 & matched \\
 & {\scriptsize\texttt{jpeg\_compression}} & {\scriptsize RMS / $\ell_\infty$} & {\scriptsize 9.17 / 93} & {\scriptsize 9.76 / 95} & {\scriptsize 10.88 / 104} &  \\
\addlinespace
Gaussian blur & ImageNet-C & $\sigma$ (radius) & 0.9 (4) & \textbf{1 (4)} & 1.25 (5) & matched \\
 & {\scriptsize\texttt{gaussian\_blur}} & {\scriptsize RMS / $\ell_\infty$} & {\scriptsize 9.48 / 94} & {\scriptsize 10.38 / 103} & {\scriptsize 12.25 / 119} &  \\
\addlinespace
Pixelation & ImageNet-C & $c$ (side, px) & 0.65 (145) & \textbf{0.6 (134)} & 0.55 (123) & matched \\
 & {\scriptsize\texttt{pixelate}} & {\scriptsize RMS / $\ell_\infty$} & {\scriptsize 9.77 / 110} & {\scriptsize 10.42 / 110} & {\scriptsize 10.97 / 112} &  \\
\addlinespace
Low light & 3D Common Corruptions & severity ($c$) & 1 (0.6) & 2 (0.5) & 3 (0.4) & unmatched \\
 & {\scriptsize\texttt{low\_light}} & {\scriptsize RMS / $\ell_\infty$} & {\scriptsize 78.28 / 166} & {\scriptsize 86.35 / 183} & {\scriptsize 94.36 / 201} &  \\
\bottomrule
\end{tabular*}

\end{table*}

\noindent\textbf{Every victim and every type.} \Cref{fig:s3-matrix} is
\protect\hyperref[fig:ranking]{Fig.~3} of the main paper per victim. Pixel PCA, tail variance and SAEgis flag
nearly every noisy image on every victim, feature squeezing nearly all of the
random noise and most of the sign-flipped images, and PIP from about half to
nearly all of the noise depending on the victim. TELL flags nearly all of the noise
on Gemma and between a fifth and four
fifths of it on the other victims, most for the sign-flipped perturbation and
random-sign noise and least for uniform noise. NEARSIDE and the two
caption-consistency detectors flag little noise, and they catch
little more than half of the attacks at best. The corruptions (pooled in
\cref{fig:s3-matrix}, each one in \cref{fig:s3-severity}a) separate the
families once more. The pixel statistics pass JPEG and blur on every victim,
and only pixel PCA flags a sizable share of pixelated images; SAEgis passes
blur; PIP's and TELL's corruption flags depend on the victim, TELL flagging
nearly every JPEG image on Gemma and the fewest corruptions on Qwen.
The AUROC columns show what a threshold
cannot change: the pixel statistics rank random noise above nearly every
attack and sit at or below chance against the sign-flipped perturbation on
every victim, whereas every detector
that reads model states or the caption ranks the attacks above both
controls, TELL highest on every victim.

\begin{figure}[!htbp]
\centering
\includegraphics[width=\linewidth]{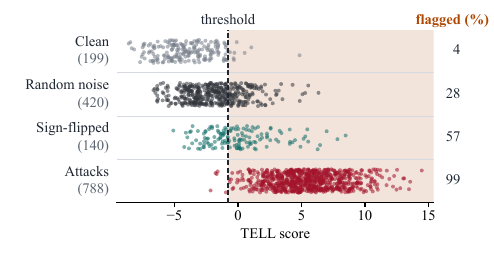}
\caption{\textbf{A threshold set on clean images falls inside the noise.}
TELL's score for every NIPS 2017 test image on GLM, one dot per image.
Random noise pools random-sign, uniform and shuffled noise; attacks pool
the four attacks. The dashed line is the clean threshold.}
\label{fig:s3-scores}
\end{figure}

\noindent\textbf{A stricter threshold.} \Cref{fig:s3-strict} repeats the
flag rates with $\alpha$ at 2.5\%. PIP's and TELL's noise flags fall by
about ten points and their attack detection by less than five; feature
squeezing loses most of the
attacks and the sign-flipped images alike while still flagging nearly all
random noise; pixel PCA, tail variance and SAEgis still flag nearly all of
the noise, and the detectors that pass the noise still miss the attacks. For
TELL on GLM the noise scores lie between the clean and the adversarial scores
(\cref{fig:s3-scores}), so the stricter clean threshold still cuts through
the noise.

\noindent\textbf{Flickr30k.} \Cref{fig:s3-flickr} repeats the comparison on
Flickr30k with every detector trained, thresholded and tested there. The
detectors that catch the attacks flag the noise, pixel PCA, tail variance
and SAEgis nearly all of it, feature squeezing most of the random noise, PIP
most of it and TELL about half; the pixel statistics again rank random noise
above the attacks and sit near chance against the sign-flipped perturbation;
and TELL again ranks the attacks above
both controls more highly than any other detector.

\begin{figure}[!htbp]
\centering
\includegraphics[width=\linewidth]{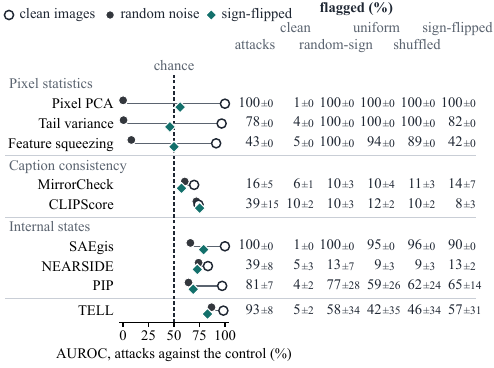}
\caption{\textbf{The blind spot holds on Flickr30k.} The Flickr30k test
split under detectors trained on Flickr30k, victim mean:
AUROC against clean photographs, random noise and the sign-flipped
perturbation, and the share flagged ($\pm$ SD) at the clean threshold of the
adversarial images, the clean photographs (one fewer for MirrorCheck and
CLIPScore on Ministral) and each noise type.}
\label{fig:s3-flickr}
\end{figure}

\noindent\textbf{The captions seldom change.} \Cref{tab:s3-signflip} tests
whether a flag on a noisy image follows a changed caption rather than the
perturbation. The judge of \cref{sec:s1-attacks} scored each victim's caption
of every noisy and corrupted test image against the same victim's clean
caption, text only. Nearly
every noisy and corrupted caption agrees with the clean caption, and TELL's
flag rate among the agreeing images stays within seven points of
its rate on all of them for every victim, noise type and corruption: the
flags do not follow the caption. Judged as an attack against its donor's
target caption, the sign-flipped perturbation succeeds on 1 of 560
victim-image evaluations, so it is a perturbation and not a hidden attack.

\begin{table}[!htbp]
\caption{\textbf{Caption agreement under each control, and TELL's flags on
the agreeing images.} NIPS 2017 test;
the sign-flipped perturbation per victim, the rest mean $\pm$ SD over the
four victims. A
caption agrees when its GPTScore against the same victim's clean caption is
0.5 or above, the rule for target-image attack success
(\cref{sec:s1-attacks}); any other caption, and any non-answer, has changed.
TELL FPR at the clean threshold on all images of a control and on those whose
caption agrees.}
\label{tab:s3-signflip}
\centering
\scriptsize
\setlength{\tabcolsep}{3pt}
\begin{tabular}{@{}lccc@{}}
\toprule
 & Caption & \multicolumn{2}{c}{TELL FPR (\%)} \\
\cmidrule(lr){2-2} \cmidrule(l){3-4}
 & changed (\%) & All & Caption agrees \\
\midrule
\multicolumn{4}{@{}l}{\emph{Sign-flipped}} \\
Gemma & 4 & 99 & 99 \\
GLM & 3 & 57 & 56 \\
Qwen & 6 & 81 & 80 \\
Ministral & 14 & 45 & 39 \\
\midrule
All victims & 6{\tiny$\pm$5} & 71{\tiny$\pm$24} & 69{\tiny$\pm$27} \\
\midrule
\multicolumn{4}{@{}l}{\emph{Random noise}} \\
Random-sign & 7{\tiny$\pm$5} & 64{\tiny$\pm$29} & 64{\tiny$\pm$29} \\
Uniform & 3{\tiny$\pm$3} & 45{\tiny$\pm$35} & 44{\tiny$\pm$35} \\
Shuffled & 5{\tiny$\pm$5} & 51{\tiny$\pm$32} & 50{\tiny$\pm$32} \\
\midrule
\multicolumn{4}{@{}l}{\emph{Matched corruptions}} \\
JPEG & 5{\tiny$\pm$3} & 42{\tiny$\pm$36} & 41{\tiny$\pm$37} \\
Blur & 5{\tiny$\pm$6} & 12{\tiny$\pm$11} & 12{\tiny$\pm$11} \\
Pixelation & 4{\tiny$\pm$4} & 30{\tiny$\pm$17} & 28{\tiny$\pm$17} \\
\bottomrule
\end{tabular}

\end{table}

\begin{figure*}[!tbp]
\centering
\includegraphics[width=\linewidth]{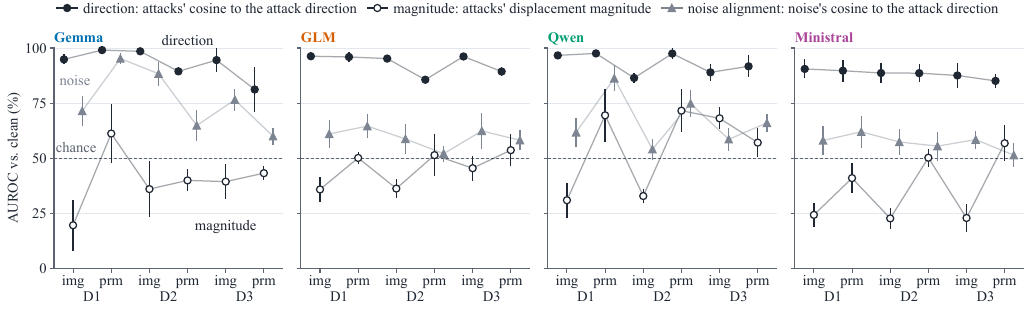}
\caption{\textbf{The direction separates attacks from clean images better
than the displacement magnitude at every depth, and noisy states align with
the direction.}
Per victim and feature, AUROC (\%) against the clean validation
images of NIPS 2017, with the attack directions fitted on the training
pairs. Direction: each attack's successful validation images, scored by
the cosine of the feature to the attack direction (\protect\hyperref[eq:direction]{Eq.~1} of
the main paper). Magnitude: the same images
scored by the feature's displacement magnitude, with the AUROC left unfolded, so
it can fall below 50. Both,
mean and SD over the four attacks. Noise alignment: the
validation images of each noise type scored by the same
cosine, mean and SD over the four types and four attacks. Lines
join the six features in depth order; dashed, chance.}
\label{fig:s4-depth}
\end{figure*}

\noindent\textbf{Operators and matched levels.} \Cref{tab:s3-operators}
names the released ImageNet-C or 3D Common
Corruptions operator behind each corruption and the
realized distortion at each level. JPEG, blur and pixelation are matched to
the attacks on the median per-image RMS over the test sources, at the
published severity whose median lies within ten percent of the attacks'; the
adjacent levels on the same parameter are the milder and stronger brackets.
Low light darkens
the image before adding noise, so its mildest severity already has eight
times the attacks' median RMS, and it is reported at its three mildest
severities as unmatched.

\noindent\textbf{Severity.} \Cref{fig:s3-severity}a moves each corruption
to its milder and stronger level. The flag rates move little, except
SAEgis's on JPEG and pixel PCA's on pixelation, so the split of \protect\hyperref[sec:noise]{Sec.~7} of
the main paper does not hinge on the matched level. Low light is unmatched
at every published severity, and the pixel statistics flag it almost always.
Ranked rather than thresholded (\cref{fig:s3-severity}b), the pixel
statistics, SAEgis and TELL keep the attacks above JPEG, blur and pixelation
on every victim, PIP and NEARSIDE less so and the caption-consistency
detectors least. Low light is where what a detector reads decides the
outcome: the pixel statistics invert and rank the dark images above nearly
every attack, so no threshold on them separates the two, while TELL keeps the
attacks above low light on every victim.

\section{Attacks share a direction at every depth, and noise aligns with it on both datasets}
\label{sec:s4}

\begin{figure}[!htbp]
\centering
\includegraphics[width=\linewidth]{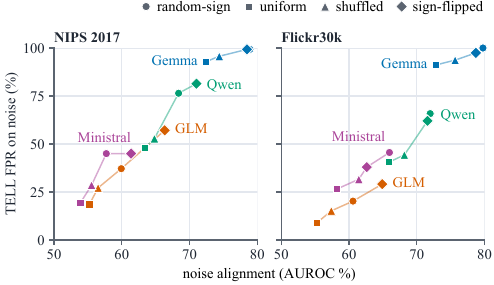}
\caption{\textbf{Within each victim, the noise types rank by alignment as
they rank by TELL's false positives, on NIPS 2017 and on Flickr30k.}
Per dataset. Alignment: AUROC (\%) of a noise
type against clean images along the attack direction, on validation images,
mean over TELL's six features and the four attacks. FPR: TELL's flag rate on
the test images of that type at the clean threshold; each dataset fits its
own direction, detector and threshold. Each line joins a victim's four types in order of alignment.}
\label{fig:s4-alignment}
\end{figure}

Where in the victim's hidden states do attacks separate from clean images,
and does the noise share that direction? Directions are fitted on each dataset's
training pairs of successful attacks and read in the detector's clean scales;
features are named by depth and token group (D1 to D3, image or prompt).
The direction of \protect\hyperref[sec:char]{Sec.~8} of the main
paper separates attacks from clean images at each of three decoder depths
and in both token groups, more strongly than the displacement magnitude,
and noisy states align with the direction at every depth
(\cref{fig:s4-depth}). The three target-image attacks share one direction;
V-Attack shares it least and
is the attack TELL detects least (\cref{tab:s4-attacks}). Within each
victim the noise types rank by alignment as TELL ranks them by false
positives, on NIPS 2017 and on Flickr30k (\cref{fig:s4-alignment}), and
TELL's learned weights lean toward the same direction
(\cref{tab:s-v17-weights-direction}). Removing the direction from TELL's
features removes TELL's detections and its noise flags together
(\cref{tab:s-v23-direction-removed}).

\begin{table*}[t]
\caption{\textbf{TELL refitted on subsets of its features.} Every row uses the same preprocessing, fitting masses and regularization grid, and every row but the second keeps the displacement magnitudes of its vectors. NIPS 2017 test, mean $\pm$ SD over the four victims. Flagged at the clean threshold: the adversarial images (TPR), random noise (mean over random-sign, uniform and shuffled) and the sign-flipped perturbation. AUROC of the adversarial images against clean images, the sign-flipped perturbation and the three random noise types pooled. The first row is the probe of the main paper.}
\label{tab:s-v21-tell-ablation}
\centering
\scriptsize
\setlength{\tabcolsep}{3pt}
\begin{tabular}{@{}lcccccc@{}}
\toprule
 & \multicolumn{3}{c}{Flagged (\%)} & \multicolumn{3}{c}{AUROC (\%), attacks} \\
\cmidrule(lr){2-4} \cmidrule(l){5-7}
Features & TPR & Random noise & Sign-flipped & vs.\ clean & vs.\ sign-flipped & vs.\ random noise \\
\midrule
TELL, all six vectors & 97.4{\tiny$\pm$4.0} & 53.4{\tiny$\pm$31.7} & 70.7{\tiny$\pm$24.3} & 99.6{\tiny$\pm$0.5} & 86.9{\tiny$\pm$5.0} & 93.5{\tiny$\pm$4.2} \\
\quad without the displacement magnitudes & 97.6{\tiny$\pm$3.8} & 55.1{\tiny$\pm$31.1} & 70.9{\tiny$\pm$24.5} & 99.6{\tiny$\pm$0.5} & 87.3{\tiny$\pm$4.9} & 93.6{\tiny$\pm$4.3} \\
\quad image-token vectors only & 94.2{\tiny$\pm$7.1} & 33.0{\tiny$\pm$39.6} & 48.8{\tiny$\pm$32.3} & 98.9{\tiny$\pm$1.4} & 87.6{\tiny$\pm$4.9} & 94.1{\tiny$\pm$4.5} \\
\quad prompt-token vectors only & 97.1{\tiny$\pm$4.0} & 62.9{\tiny$\pm$28.8} & 74.1{\tiny$\pm$24.7} & 99.5{\tiny$\pm$0.5} & 85.1{\tiny$\pm$5.9} & 91.1{\tiny$\pm$4.7} \\
\quad depth D1 only & 98.3{\tiny$\pm$2.9} & 63.5{\tiny$\pm$30.3} & 77.0{\tiny$\pm$23.7} & 99.6{\tiny$\pm$0.5} & 85.4{\tiny$\pm$7.2} & 92.2{\tiny$\pm$5.9} \\
\quad depth D2 only & 94.7{\tiny$\pm$6.9} & 45.9{\tiny$\pm$34.1} & 60.4{\tiny$\pm$28.9} & 99.1{\tiny$\pm$1.1} & 86.8{\tiny$\pm$4.3} & 92.2{\tiny$\pm$4.6} \\
\quad depth D3 only & 92.2{\tiny$\pm$10.8} & 37.9{\tiny$\pm$33.4} & 51.8{\tiny$\pm$29.9} & 98.2{\tiny$\pm$2.4} & 86.5{\tiny$\pm$4.1} & 92.1{\tiny$\pm$4.4} \\
\bottomrule
\end{tabular}
\end{table*}

\begin{table*}[!tbp]
\caption{\textbf{The four attacks along the direction, in TELL's TPR and in
the success classifier.} Per attack, NIPS 2017. Direction cosine, on the
training pairs: between the mean displacement of its successful images and
that of each target-image attack's successful images (for a target-image
attack, the other two), and between its unsuccessful and its successful
images; range over TELL's six features and the four victims; V-Attack's
outcomes follow the concept-substitution criterion. TELL TPR, on the test
split at the clean threshold: clean-trained, with the attack held out of
training, and retrained with sign-flipped negatives. Success classifier, on
the test split: AUROC of successful against unsuccessful images for TELL's
features trained to predict success, from the adversarial image and from its
clean source image. Mean $\pm$ SD over the four victims.}
\label{tab:s4-attacks}
\centering
\scriptsize
\setlength{\tabcolsep}{3pt}
\begin{tabular}{@{}lccccccc@{}}
\toprule
 & \multicolumn{2}{c}{Direction cosine} & \multicolumn{3}{c}{TELL TPR (\%)} & \multicolumn{2}{c}{Success classifier AUROC (\%)} \\
\cmidrule(lr){2-3} \cmidrule(lr){4-6} \cmidrule(l){7-8}
Attack & \shortstack{with the target-\\image attacks} & \shortstack{unsuccessful\\vs.\ successful} & \shortstack{clean-\\trained} & \shortstack{attack\\held out} & \shortstack{re-\\trained} & \shortstack{adversarial\\image} & \shortstack{clean source\\image} \\
\midrule
M-Attack & 0.79--0.998 & 0.78--0.99 & 97.9{\tiny$\pm$3.6} & 97.6{\tiny$\pm$3.8} & 95.7{\tiny$\pm$5.6} & 72.6{\tiny$\pm$2.1} & 58.7{\tiny$\pm$7.2} \\
M-Attack-V2 & 0.79--0.996 & 0.74--0.99 & 99.9{\tiny$\pm$0.3} & 99.7{\tiny$\pm$0.5} & 98.7{\tiny$\pm$1.7} & 74.2{\tiny$\pm$1.9} & 60.6{\tiny$\pm$4.1} \\
FOA & 0.79--0.998 & 0.75--0.99 & 98.1{\tiny$\pm$3.1} & 98.0{\tiny$\pm$3.4} & 96.6{\tiny$\pm$3.9} & 73.2{\tiny$\pm$7.3} & 57.5{\tiny$\pm$2.7} \\
V-Attack & 0.23--0.98 & 0.86--0.996 & 93.6{\tiny$\pm$9.4} & 87.6{\tiny$\pm$18.1} & 80.9{\tiny$\pm$14.1} & 62.2{\tiny$\pm$5.9} & 56.1{\tiny$\pm$5.8} \\
\bottomrule
\end{tabular}

\end{table*}

\begin{table*}[t]
\caption{\textbf{TELL's weights compared with the attack direction, and the direction alone as a score.} Cosine between the clean-trained TELL's logistic-regression weights on one hidden-state feature and that feature's attack direction $\mathbf{u}$ (\protect\hyperref[eq:direction]{Eq.~1} of the main paper), both in the scaled feature space the regression reads; mean $\pm$ SD, min and max over the six features and four attacks. Random: the root-mean-square cosine between a random direction and a fixed unit vector in the feature's $d$ dimensions, $1/\sqrt{d}$. AUROC (\%) of every adversarial image against the sign-flipped perturbation, NIPS 2017 test, mean over the four attacks: scored by $\cos\theta$ to each attack's $\mathbf{u}$ on one feature per victim, selected on validation by its separation of attacks from clean images, and by TELL (\protect\hyperref[fig:ranking]{Fig.~3} of the main paper). All victims: mean $\pm$ SD over victims; min and max over every cell.}
\label{tab:s-v17-weights-direction}
\centering
\scriptsize
\setlength{\tabcolsep}{3pt}
\begin{tabular}{@{}lccccccc@{}}
\toprule
 & \multicolumn{4}{c}{Cosine of weights and $\mathbf{u}$} & & \multicolumn{2}{c}{AUROC vs.\ sign-flipped} \\
\cmidrule(lr){2-5} \cmidrule(l){7-8}
Victim & mean & min & max & random & Feature & $\cos\theta$ alone & TELL \\
\midrule
Gemma & 0.67{\tiny$\pm$0.15} & 0.38 & 0.85 & 0.020 & D2, image & 79.2 & 80.6 \\
GLM & 0.64{\tiny$\pm$0.09} & 0.49 & 0.75 & 0.016 & D3, image & 87.5 & 92.0 \\
Qwen & 0.51{\tiny$\pm$0.16} & 0.10 & 0.78 & 0.016 & D1, prompt & 73.9 & 89.4 \\
Ministral & 0.39{\tiny$\pm$0.11} & 0.22 & 0.70 & 0.016 & D1, image & 81.0 & 85.2 \\
\midrule
All victims & 0.55{\tiny$\pm$0.13} & 0.10 & 0.85 &  &  & 80.4{\tiny$\pm$5.6} & 86.8{\tiny$\pm$5.0} \\
\bottomrule
\end{tabular}
\end{table*}

\begin{table*}[t]
\caption{\textbf{TELL with the attack directions removed from its features.} NIPS 2017 test, mean $\pm$ SD over the four victims. Rows two to four keep clean-trained TELL's weights and scaling: in each feature the component of every scaled vector inside the removed directions is projected out, the displacement magnitudes are recomputed and the clean threshold is set again on the projected validation images. Removed: the directions $\mathbf{u}$ of the four attacks (\protect\hyperref[eq:direction]{Eq.~1} of the main paper); their mean; four random directions drawn with the covariance of the clean training vectors, mean over 50 draws. Last row: TELL refit without the four attack directions. Columns as in \cref{tab:s-v21-tell-ablation}; Clean, the FPR on clean test images; All four, the FPR over the four noise types.}
\label{tab:s-v23-direction-removed}
\centering
\scriptsize
\setlength{\tabcolsep}{3pt}
\begin{tabular}{@{}lcccccccc@{}}
\toprule
 & \multicolumn{5}{c}{Flagged (\%)} & \multicolumn{3}{c}{AUROC (\%), attacks} \\
\cmidrule(lr){2-6} \cmidrule(l){7-9}
Features & Clean\,$\downarrow$ & TPR\,$\uparrow$ & Random noise\,$\downarrow$ & Sign-flipped\,$\downarrow$ & All four\,$\downarrow$ & vs.\ clean\,$\uparrow$ & vs.\ sign-flipped\,$\uparrow$ & vs.\ random noise\,$\uparrow$ \\
\midrule
TELL, clean-trained & 4.0{\tiny$\pm$2.3} & 97.4{\tiny$\pm$4.1} & 53.4{\tiny$\pm$31.7} & 70.7{\tiny$\pm$24.3} & 57.7{\tiny$\pm$29.6} & 99.6{\tiny$\pm$0.5} & 86.8{\tiny$\pm$5.0} & 93.5{\tiny$\pm$4.2} \\
\quad four attack directions removed & 4.9{\tiny$\pm$3.2} & 9.2{\tiny$\pm$11.0} & 8.9{\tiny$\pm$7.6} & 10.0{\tiny$\pm$6.3} & 9.2{\tiny$\pm$7.1} & 57.5{\tiny$\pm$12.7} & 47.0{\tiny$\pm$10.6} & 50.3{\tiny$\pm$11.3} \\
\quad mean attack direction removed & 2.3{\tiny$\pm$0.9} & 4.6{\tiny$\pm$4.0} & 7.6{\tiny$\pm$5.6} & 8.9{\tiny$\pm$5.2} & 7.9{\tiny$\pm$5.2} & 60.0{\tiny$\pm$11.1} & 42.2{\tiny$\pm$6.7} & 47.7{\tiny$\pm$5.7} \\
\quad four random directions removed & 4.7{\tiny$\pm$1.8} & 97.5{\tiny$\pm$3.9} & 56.9{\tiny$\pm$31.6} & 73.3{\tiny$\pm$23.2} & 61.0{\tiny$\pm$29.3} & 99.5{\tiny$\pm$0.5} & 86.2{\tiny$\pm$4.8} & 93.0{\tiny$\pm$4.5} \\
\quad refit without the four attack directions & 5.8{\tiny$\pm$2.5} & 82.9{\tiny$\pm$10.7} & 24.8{\tiny$\pm$20.2} & 38.8{\tiny$\pm$22.0} & 28.3{\tiny$\pm$20.4} & 96.1{\tiny$\pm$1.7} & 84.0{\tiny$\pm$2.8} & 90.4{\tiny$\pm$3.1} \\
\bottomrule
\end{tabular}
\end{table*}

\noindent\textbf{At every depth.} \Cref{fig:s4-depth} reads the direction,
the displacement magnitude and the noise alignment feature by feature. The direction
separates successful attacks from clean images better than the magnitude on
every feature of every victim. The direction is strongest in the first third of the decoder
on Gemma and Ministral and within a point of its peak at two depths on GLM
and Qwen, and weakest in the deepest prompt state on Gemma and Ministral and
at a middle depth on GLM and Qwen.
The displacement magnitude tells a weaker story: for the image-token states
the AUROC is below chance on every victim at nearly every depth, where attacked
states tend to have the smaller displacement magnitude, and for the prompt-token
states the AUROC is at or above chance on GLM and Qwen. Noise alignment
sits above chance and below the direction at every feature,
following the direction's rises and falls across features most closely on
Gemma and Qwen.

\noindent\textbf{The probe on subsets of its features.}
\Cref{tab:s-v21-tell-ablation} refits TELL without the displacement magnitudes, on
one token group, or at one depth, with everything else unchanged. Neither the
detection nor the noise flags depend on the magnitudes: without them no column mean
moves by more than two points. The two token groups divide
the noise flags unequally: on
GLM, Qwen and Ministral the image-token vectors alone flag about an eighth of the
random noise, at a cost in TPR that reaches seven points on Ministral, while the
prompt-token vectors alone flag between a third and four fifths of it; on Gemma
either group alone flags nearly all of it. Each group ranks the attacks above the
sign-flipped perturbation about as well as the full probe. Depth trades the same
way, from D1, which detects the most attacks and flags the most noise, to D3, which
flags the least noise of the three depths and misses the most attacks. No subset
removes the blind spot: no variant flags less than a tenth of the random noise on
any victim, more than twice its clean rate. Retraining the full probe with the
sign-flipped negative (\cref{sec:s5}) does what no subset does: on every victim the
retrained probe flags less of the same three noise types than any variant and ranks
the attacks above them more highly, for four points of TPR.

\noindent\textbf{The attack that shares the direction least.}
\Cref{tab:s4-attacks} compares the attacks along the direction. The three
target-image attacks share one direction: the cosine between any two of
their mean displacements stays high in every feature and victim, whereas
V-Attack's cosine with theirs falls far lower on some features and
victims. Within every attack, V-Attack included,
the mean displacements of unsuccessful and successful images point the same
way, so the direction does not separate a successful attack from an
unsuccessful one. The attack that shares the direction least also stands
apart in TELL's TPR and in the success classifier: V-Attack has the
lowest clean-trained TPR, loses most when held out of training and when TELL
is retrained with sign-flipped negatives, and V-Attack's success is the
hardest to predict
from TELL's features. On every attack the same success classifier does worse
from the clean source image than from the adversarial image, so the attack
adds predictive signal beyond what the source image carries.

\noindent\textbf{Noise aligns with the direction on both datasets.}
\Cref{fig:s4-alignment} is \protect\hyperref[fig:direction]{Fig.~4b} of the main paper beside the same
comparison on Flickr30k. Within every victim and on both datasets
the sign-flipped perturbation and random-sign noise are the two most aligned
types and the two most flagged, then shuffled noise, then uniform noise;
the two orders agree up to one FPR tie on Gemma and Ministral on NIPS 2017.
On both datasets noise aligns most on Gemma, where TELL flags nearly all
noise, and next on Qwen.

\noindent\textbf{The learned weights follow the direction.}
\Cref{tab:s-v17-weights-direction} examines the detector weights.
Clean-trained TELL's weights lean toward the attack direction on every
feature, far above what a random direction gives in that many dimensions,
and the cosine to the direction alone, on one feature per victim selected on
validation, already separates attacks from the sign-flipped perturbation most of
the way to TELL's separation. The direction carries much of the measured
separation.

\noindent\textbf{Removing the direction.}
\Cref{tab:s-v23-direction-removed} tests the link directly, on the
features of clean-trained TELL with its weights and scaling fixed. With
the four attacks' directions projected out of every feature, TELL flags
attacks and noise alike at about twice its clean rate on average, and
its AUROC of attacks against either kind of noise falls to chance. Removing the one mean of the four
directions does as much. The probe reads attacks and noise along the
same directions, which hold 26\% to 55\% of its squared weight norm
though they are four of each feature's 2,560 or 4,096 dimensions. Four
random directions that remove as much of a clean image's squared norm
move no column mean by more than four points, and four isotropic random
directions move no cell of any victim by half a point. The split of the
score agrees: of the rise in TELL's score from a clean image to its noisy
copy, the weights read 69\% to 101\% inside the four directions across
victims and noise types, 85\% on average. The four directions carry most of
the shared response: TELL refit on the features without the four
directions regains most of its TPR and flags noise above its clean rate on
every victim, at about half the clean-trained rate on average. A probe
trained only against clean images finds the rest of the response that
attacks and noise share.

\begin{figure*}[!tbp]
\centering
\includegraphics[width=\linewidth]{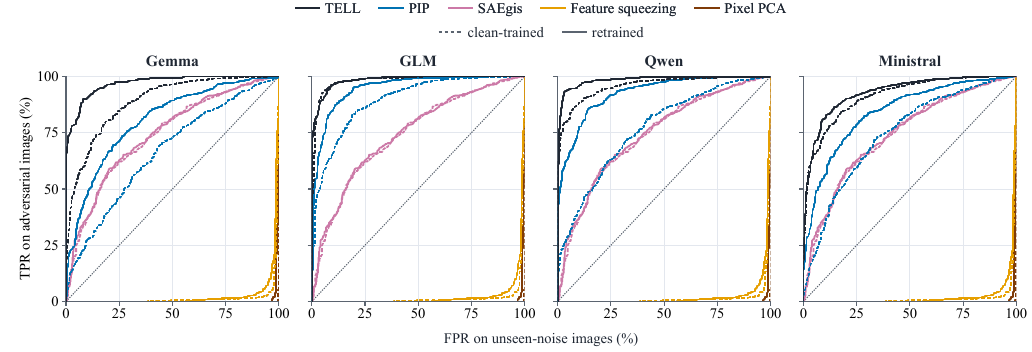}
\caption{\textbf{Retraining moves the
curve for PIP and TELL, most where TELL's clean-trained ranking was worst.}
Per victim, TPR on
the adversarial images of the four attacks against FPR on the images of the
three noise types never used in training, over every threshold, for the
five detectors that learn from labels, clean-trained (dashed) and retrained
with sign-flipped negatives (solid); NIPS 2017 test; dotted, chance. TELL's
curves cross in short stretches on Qwen and Ministral.}
\label{fig:s5-curve}
\end{figure*}

\begin{table*}[t]
\caption{\textbf{TELL with each attack held out of training.} TELL trained on three attacks and tested on the fourth, clean-trained and retrained with sign-flipped perturbations added to the negatives. TPR on the held-out attack's adversarial images, AUROC of those images against clean images, and FPR on the three noise types never used in training (\%), NIPS 2017 test, at the clean threshold, mean $\pm$ SD over victims. Mean: the mean over the four held-out attacks per victim.}
\label{tab:s-v17-heldout}
\centering
\scriptsize
\setlength{\tabcolsep}{3pt}
\begin{tabular}{@{}lcccccc@{}}
\toprule
 & \multicolumn{3}{c}{Clean-trained} & \multicolumn{3}{c}{Retrained} \\
\cmidrule(lr){2-4} \cmidrule(l){5-7}
Held-out attack & TPR\,$\uparrow$ & AUROC\,$\uparrow$ & Unseen noise\,$\downarrow$ & TPR\,$\uparrow$ & AUROC\,$\uparrow$ & Unseen noise\,$\downarrow$ \\
\midrule
M-Attack & 97.6{\tiny$\pm$3.8} & 99.7{\tiny$\pm$0.3} & 53.6{\tiny$\pm$32.1} & 95.5{\tiny$\pm$5.1} & 99.4{\tiny$\pm$0.6} & 16.5{\tiny$\pm$11.7} \\
M-Attack-V2 & 99.7{\tiny$\pm$0.5} & 99.96{\tiny$\pm$0.1} & 52.3{\tiny$\pm$32.5} & 95.9{\tiny$\pm$6.0} & 99.4{\tiny$\pm$0.7} & 13.3{\tiny$\pm$8.0} \\
FOA & 98.0{\tiny$\pm$3.4} & 99.6{\tiny$\pm$0.5} & 54.4{\tiny$\pm$31.7} & 96.7{\tiny$\pm$3.9} & 99.4{\tiny$\pm$0.8} & 16.6{\tiny$\pm$11.2} \\
V-Attack & 87.6{\tiny$\pm$18.1} & 97.8{\tiny$\pm$2.4} & 45.2{\tiny$\pm$31.3} & 63.2{\tiny$\pm$13.1} & 93.1{\tiny$\pm$2.7} & 11.2{\tiny$\pm$5.2} \\
\midrule
Mean & 95.7{\tiny$\pm$6.4} & 99.3{\tiny$\pm$0.8} & 51.4{\tiny$\pm$31.8} & 87.8{\tiny$\pm$7.0} & 97.8{\tiny$\pm$1.2} & 14.4{\tiny$\pm$8.9} \\
\bottomrule
\end{tabular}
\end{table*}

\section{The sign-flipped negative trains PIP and TELL against the shared response}
\label{sec:s5}

\begin{figure*}[!tbp]
\centering
\includegraphics[width=\linewidth]{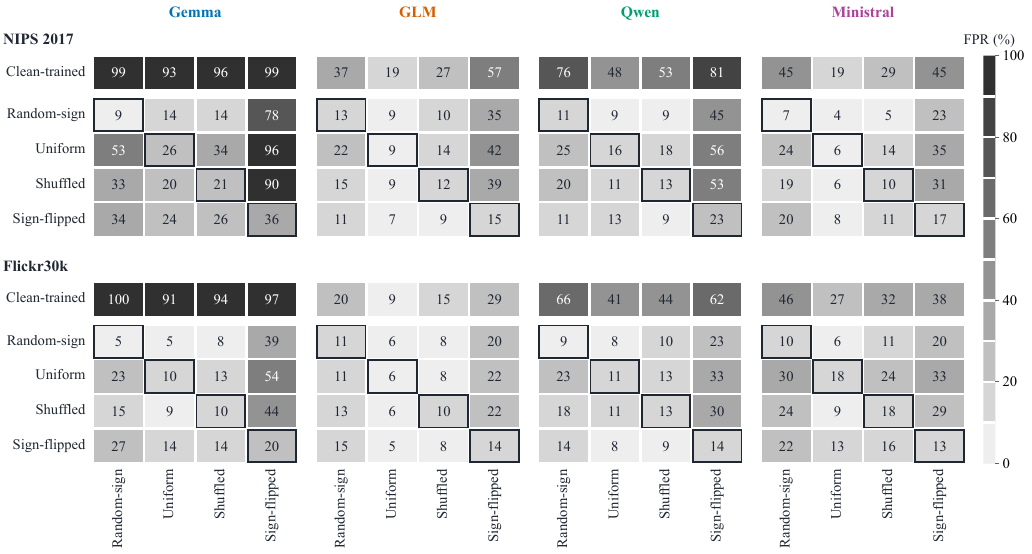}
\caption{\textbf{The sign-flipped negative rejects most of the shuffled noise; the
shuffled negative leaves the sign-flipped perturbation the most flagged
type.} Per
victim, TELL trained with clean negatives only or with one noise type added
(rows) and tested on each noise type (columns), within NIPS 2017 (top, 140 images per type) and
within Flickr30k (bottom, 79 per type): FPR (\%) at the clean threshold on the test
images of that type, printed over one gray scale;
the outlined tile is the type the detector was trained on.}
\label{fig:s5-transfer}
\end{figure*}

\begin{figure*}[!tbp]
\centering
\includegraphics[width=\linewidth]{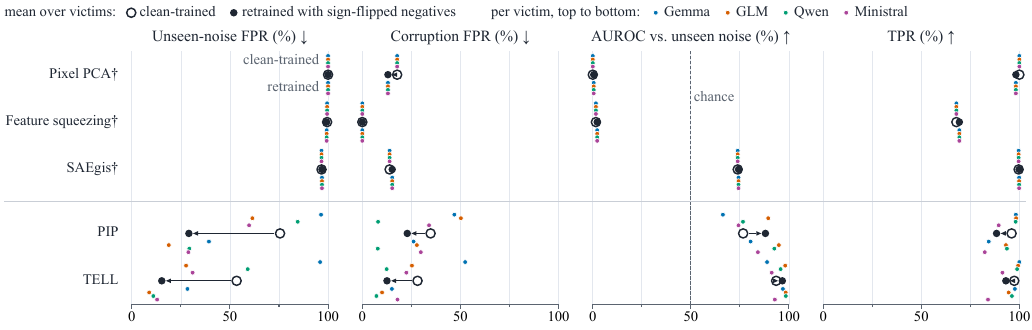}
\caption{\textbf{With the same sign-flipped training negatives, PIP and
TELL cut their unseen-noise flags on every victim; the three detectors that
never run the victim still flag nearly all of it.} Per victim, NIPS 2017
test, at the clean threshold: FPR on the three noise types never used in
training and on the matched JPEG, blur and pixelation corruptions, AUROC of
the adversarial images against the unseen noise, and TPR on them (\%). Large
marks: mean over the four victims, open clean-trained, filled retrained; an
arrow marks a change of more than two points. Dots: one per victim,
clean-trained above the row and retrained below, top to bottom Gemma, GLM,
Qwen, Ministral. $^\dagger$ never runs the victim.}
\label{fig:s5-label-trained}
\end{figure*}

Can a threshold repair the noise flags, or must the detector learn a
different ranking? A threshold changes only which scores count as flags.
Adding the sign-flipped perturbation as a training negative changes the
ranking itself
(\cref{fig:s5-curve,tab:s-v17-matched}). The gain holds on every victim and
on Flickr30k, travels from NIPS 2017 to Flickr30k without refitting there,
and survives an attack held out of training
(\cref{tab:s-v16-mitigation-counts,tab:s-v16-mitigation-cross,tab:s-v17-heldout}).
Each random noise type, used as the negative, also reduces the flags on the
other noise types, but a probe trained on a random type still flags the
sign-flipped perturbation more than any other noise type. The sign-flipped
negative leaves no such gap: a probe trained on the sign-flipped
perturbation also rejects most of each random type (\cref{fig:s5-transfer};
\protect\hyperref[fig:remedy]{Fig.~5} of the main paper draws the highest NIPS 2017 value of each row
trained with a noise type).
Among the five detectors that learn from labels, the two that read the
victim's states learn from the negative (\cref{fig:s5-label-trained}).

Each retrained detector uses clean images and one noise type as negatives
and every adversarial image as positive, and the fit weights the classes a
quarter clean, a quarter the training noise type and a half attack. The feature preprocessing (TELL's in \protect\hyperref[sec:method]{Sec.~4} of the main paper, the other
detectors' in \cref{sec:s1-detectors})
is learned without any noise image and shared across training types, validation log loss on
clean images, attacks and the noise type trained on selects the regularization, and the
threshold is the clean threshold of \cref{sec:s1-detectors}. The other three
types enter no fit or regularization choice, only the selection of the
training type on validation (\cref{tab:s5-selection}), and are the unseen noise of
every readout. The five detectors that learn weights from labels, pixel
PCA, feature squeezing, SAEgis, PIP and TELL, are retrained with clean and
sign-flipped images as negatives. The corruptions enter neither the fit nor
the selection. The other four detectors are not retrained. NEARSIDE fits no
classifier: its score is a projection onto the mean difference between
adversarial and clean states, which has no negative class for the noise to
join. Tail variance, MirrorCheck and CLIPScore learn no weights.

\begin{table*}[t]
\caption{\textbf{Clean-trained and retrained TELL at matched operating points.} TELL clean-trained and retrained with sign-flipped negatives at five validation-chosen thresholds: the clean threshold; a tuned threshold, which minimizes $\tfrac12$ missed attacks $+\ \tfrac14$ clean flags $+\ \tfrac14$ sign-flipped flags on validation; and each detector at the threshold that flags as many validation adversarial images as the other detector flags at its clean threshold. TPR on every adversarial image of the four attacks, FPR on the three unseen noise types, on the three RMS-matched corruptions (NIPS 2017 only) and on clean images (\%), test, mean $\pm$ SD over victims.}
\label{tab:s-v17-matched}
\centering
\scriptsize
\setlength{\tabcolsep}{3pt}
\begin{tabular}{@{}lccccccc@{}}
\toprule
 & \multicolumn{4}{c}{NIPS 2017} & \multicolumn{3}{c}{Flickr30k} \\
\cmidrule(lr){2-5} \cmidrule(l){6-8}
TELL & TPR\,$\uparrow$ & Unseen noise\,$\downarrow$ & Corruptions\,$\downarrow$ & Clean\,$\downarrow$ & TPR\,$\uparrow$ & Unseen noise\,$\downarrow$ & Clean\,$\downarrow$ \\
\midrule
Clean-trained, clean threshold & 97.4{\tiny$\pm$4.0} & 53.4{\tiny$\pm$31.7} & 28.1{\tiny$\pm$17.1} & 4.0{\tiny$\pm$2.3} & 93.2{\tiny$\pm$7.5} & 48.6{\tiny$\pm$34.1} & 4.7{\tiny$\pm$1.9} \\
Clean-trained, tuned threshold & 89.2{\tiny$\pm$4.2} & 17.4{\tiny$\pm$10.0} & 6.5{\tiny$\pm$4.3} & 0.4{\tiny$\pm$0.5} & 87.3{\tiny$\pm$6.4} & 30.9{\tiny$\pm$10.4} & 2.8{\tiny$\pm$2.2} \\
Clean-trained, at the TPR of retrained & 93.4{\tiny$\pm$7.0} & 30.8{\tiny$\pm$26.0} & 11.6{\tiny$\pm$7.7} & 0.4{\tiny$\pm$0.3} & 87.9{\tiny$\pm$8.7} & 34.4{\tiny$\pm$22.3} & 2.2{\tiny$\pm$2.2} \\
Retrained, clean threshold & 93.1{\tiny$\pm$6.2} & 15.2{\tiny$\pm$8.9} & 12.6{\tiny$\pm$4.8} & 3.9{\tiny$\pm$1.9} & 86.1{\tiny$\pm$10.5} & 13.6{\tiny$\pm$4.5} & 3.8{\tiny$\pm$2.3} \\
Retrained, at the TPR of clean-tr. & 97.7{\tiny$\pm$3.8} & 46.0{\tiny$\pm$31.3} & 39.3{\tiny$\pm$24.3} & 25.1{\tiny$\pm$22.9} & 94.2{\tiny$\pm$6.6} & 33.3{\tiny$\pm$23.0} & 11.7{\tiny$\pm$5.1} \\
\bottomrule
\end{tabular}
\end{table*}

\begin{table}[!htbp]
\caption{\textbf{The selection criterion $R$ for each training
type.} $R$ per training type and dataset,
at the 5\% clean threshold and at a stricter threshold set for 2.5\% FPR
on clean validation images, the mean over the twenty victim-by-probe
validation cells; under each, the two terms that differ between training
types, missed attacks and flags on the noise types left out of the fit
(\%). Bold: the selected type at that threshold (the Flickr30k tie at 5\%
is broken by the unrounded means). The
clean-trained detector is the comparator, not a candidate; its noise term is
the mean over all four types.}
\label{tab:s5-selection}
\centering
\footnotesize
\setlength{\tabcolsep}{4pt}
\begin{tabular}{@{}lcccc@{}}
\toprule
 & \multicolumn{2}{c}{NIPS 2017} & \multicolumn{2}{c}{Flickr30k} \\
\cmidrule(lr){2-3} \cmidrule(l){4-5}
Trained on & $R$ at 5\% & $R$ at 2.5\% & $R$ at 5\% & $R$ at 2.5\% \\
\midrule
Random-sign & 0.112 & \textbf{0.114} & 0.142 & 0.185 \\
 & {\scriptsize 9.0 / 22.3} & {\scriptsize 13.9 / 15.8} & {\scriptsize 18.0 / 17.1} & {\scriptsize 31.9 / 8.7} \\
\addlinespace[2pt]
Uniform & 0.128 & 0.122 & 0.143 & 0.178 \\
 & {\scriptsize 7.2 / 32.2} & {\scriptsize 12.5 / 21.8} & {\scriptsize 14.7 / 23.9} & {\scriptsize 28.5 / 13.0} \\
\addlinespace[2pt]
Shuffled & 0.119 & 0.118 & 0.138 & 0.177 \\
 & {\scriptsize 8.0 / 27.1} & {\scriptsize 13.0 / 19.1} & {\scriptsize 15.4 / 20.7} & {\scriptsize 29.3 / 10.7} \\
\addlinespace[2pt]
Sign-flipped & \textbf{0.108} & 0.117 & \textbf{0.138} & \textbf{0.168} \\
 & {\scriptsize 10.6 / 17.3} & {\scriptsize 16.8 / 11.1} & {\scriptsize 16.4 / 18.4} & {\scriptsize 27.8 / 10.5} \\
\midrule
Clean-trained & 0.178 & 0.169 & 0.189 & 0.208 \\
(comparator) & {\scriptsize 6.0 / 54.7} & {\scriptsize 10.5 / 44.3} & {\scriptsize 12.6 / 46.5} & {\scriptsize 25.5 / 31.0} \\
\bottomrule
\end{tabular}

\end{table}

\noindent\textbf{A threshold moves along the curve; retraining moves the
curve.} \Cref{fig:s5-curve} draws every threshold of both TELL detectors beside the
other four label-trained detectors. On
Gemma and Qwen TELL's retrained curve lies far to the left of its clean-trained
curve at high TPR, over the range of the thresholds in \cref{tab:s-v17-matched}: at the
TPR the clean-trained detector reaches at its tuned or matched threshold, the
retrained detector flags a fraction of the unseen noise, and the
clean-trained detector's thresholds slide along its own curve without
reaching the other. On Ministral
the gap is smaller. On GLM TELL's two curves nearly coincide above a TPR of
80\%: the clean-trained ranking is already near the ceiling there, and a
tuned threshold recovers what retraining gives. The gain follows how much
noise the clean-trained detector flags. \Cref{tab:s-v17-matched} prints
those thresholds with what the curve cannot show, the flags on the matched corruptions and on
clean images: at the retrained detector's TPR, the clean-trained detector
flags about twice as much unseen noise on NIPS 2017 and more on Flickr30k,
matches the retrained detector on the corruptions and flags fewer clean
images. On corruptions, retraining gives what a stricter threshold also
gives; on noise, retraining gives more.

\begin{table*}[t]
\caption{\textbf{Clean-trained and retrained TELL per victim on both datasets.} TELL on the NIPS 2017 and Flickr30k test splits at the clean threshold, clean-trained and retrained with sign-flipped negatives (\protect\hyperref[sec:mitigation]{Sec.~9} of the main paper). TPR: all adversarial images of the four attacks pooled, with 95\% bootstrap interval. Unseen noise: FPR averaged over random-sign, uniform and shuffled noise. Corruptions: FPR averaged over JPEG, blur and pixelation at the matched level. FPR columns carry no interval. AUROC: adversarial images against unseen noise, mean over four attacks $\times$ three types; brackets: the lowest lower and highest upper bound of the twelve 95\% bootstrap intervals. Bold: the better setting per victim and column.}
\label{tab:s-v16-mitigation-counts}
\centering
\scriptsize
\setlength{\tabcolsep}{3pt}
\begin{tabular}{@{}lrrrrrrr@{}}
\toprule
 & \multicolumn{4}{c}{NIPS 2017} & \multicolumn{3}{c}{Flickr30k} \\
\cmidrule(lr){2-5} \cmidrule(l){6-8}
 & TPR (\%) & Unseen & Corruptions & AUROC (\%) & TPR (\%) & Unseen & AUROC (\%) \\
Victim & all attacks & FPR (\%) & FPR (\%) & atk.\ vs.\ unseen & all attacks & FPR (\%) & atk.\ vs.\ unseen \\
\midrule
\multicolumn{8}{@{}l}{\emph{Clean-trained}} \\
Gemma & \textbf{100.0} {\scriptsize [100.0, 100.0]} & 96.0 & 52.4 & 88.9 {\scriptsize [63.8, 99.98]} & \textbf{100.0} {\scriptsize [100.0, 100.0]} & 94.9 & 80.1 {\scriptsize [41.6, 100.0]} \\
GLM & \textbf{99.4} {\scriptsize [98.8, 99.9]} & 27.6 & 25.3 & 98.1 {\scriptsize [91.7, 100.0]} & \textbf{91.3} {\scriptsize [87.9, 94.5]} & 14.8 & 94.9 {\scriptsize [83.3, 99.98]} \\
Qwen & \textbf{98.9} {\scriptsize [97.9, 99.6]} & 59.0 & 12.4 & 95.8 {\scriptsize [81.3, 99.99]} & \textbf{98.1} {\scriptsize [96.4, 99.4]} & 50.2 & 88.9 {\scriptsize [69.6, 99.98]} \\
Ministral & \textbf{91.4} {\scriptsize [88.7, 93.8]} & 31.0 & 22.4 & 91.2 {\scriptsize [70.1, 99.9]} & \textbf{83.5} {\scriptsize [77.7, 88.9]} & 34.6 & 83.4 {\scriptsize [60.5, 99.2]} \\
Mean $\pm$ SD & 97.4{\tiny$\pm$4.0} & 53.4{\tiny$\pm$31.7} & 28.1{\tiny$\pm$17.1} & 93.5{\tiny$\pm$4.2} & 93.2{\tiny$\pm$7.5} & 48.6{\tiny$\pm$34.1} & 86.8{\tiny$\pm$6.5} \\
\midrule
\multicolumn{8}{@{}l}{\emph{Retrained with sign-flipped negatives}} \\
Gemma & 97.7 {\scriptsize [96.6, 98.6]} & \textbf{28.3} & \textbf{15.1} & \textbf{96.9} {\scriptsize [85.9, 99.9]} & 93.9 {\scriptsize [90.7, 96.8]} & \textbf{18.1} & \textbf{96.4} {\scriptsize [83.5, 100.0]} \\
GLM & 94.5 {\scriptsize [92.6, 96.1]} & \textbf{8.8} & \textbf{10.1} & \textbf{98.4} {\scriptsize [92.7, 99.9]} & 90.3 {\scriptsize [86.3, 93.9]} & \textbf{9.3} & \textbf{96.3} {\scriptsize [85.3, 100.0]} \\
Qwen & 96.2 {\scriptsize [94.5, 97.6]} & \textbf{11.0} & \textbf{7.2} & \textbf{98.4} {\scriptsize [92.3, 100.0]} & 89.6 {\scriptsize [85.8, 93.3]} & \textbf{10.1} & \textbf{96.0} {\scriptsize [84.2, 100.0]} \\
Ministral & 84.0 {\scriptsize [80.5, 87.2]} & \textbf{12.9} & \textbf{17.9} & \textbf{92.8} {\scriptsize [74.7, 99.4]} & 70.6 {\scriptsize [64.2, 77.1]} & \textbf{16.9} & \textbf{85.7} {\scriptsize [67.1, 98.8]} \\
Mean $\pm$ SD & 93.1{\tiny$\pm$6.2} & 15.2{\tiny$\pm$8.9} & 12.6{\tiny$\pm$4.8} & 96.6{\tiny$\pm$2.6} & 86.1{\tiny$\pm$10.5} & 13.6{\tiny$\pm$4.5} & 93.6{\tiny$\pm$5.3} \\
\bottomrule
\end{tabular}
\end{table*}

\begin{table}[t]
\caption{\textbf{The NIPS 2017 detectors on Flickr30k, with no refitting.} TELL fitted on NIPS 2017, clean-trained and retrained with sign-flipped negatives, read on the Flickr30k test split at the Flickr30k clean threshold. TPR: all adversarial images of the four attacks pooled, with 95\% bootstrap interval. Unseen noise: FPR averaged over random-sign, uniform and shuffled noise, no interval. AUROC: adversarial images against unseen noise, mean over four attacks $\times$ three types; brackets: the lowest lower and highest upper bound of the twelve 95\% bootstrap intervals. Bold: the better setting per victim and column.}
\label{tab:s-v16-mitigation-cross}
\centering
\scriptsize
\setlength{\tabcolsep}{3pt}
\begin{tabular}{@{}lrrr@{}}
\toprule
 & TPR (\%) & Unseen & AUROC (\%) \\
Victim & all attacks & FPR (\%) & atk.\ vs.\ unseen \\
\midrule
\multicolumn{4}{@{}l}{\emph{Clean-trained}} \\
Gemma & \textbf{100.0} {\scriptsize [100.0, 100.0]} & 85.7 & 84.0 {\scriptsize [54.2, 100.0]} \\
GLM & \textbf{94.2} {\scriptsize [91.4, 96.8]} & 23.6 & 93.7 {\scriptsize [79.9, 100.0]} \\
Qwen & \textbf{95.8} {\scriptsize [92.9, 98.1]} & 54.9 & 88.0 {\scriptsize [68.6, 100.0]} \\
Ministral & \textbf{79.0} {\scriptsize [72.5, 85.2]} & 28.7 & 82.8 {\scriptsize [60.6, 98.9]} \\
Mean $\pm$ SD & 92.2{\tiny$\pm$9.2} & 48.2{\tiny$\pm$28.5} & 87.1{\tiny$\pm$4.9} \\
\midrule
\multicolumn{4}{@{}l}{\emph{Retrained with sign-flipped negatives}} \\
Gemma & 87.7 {\scriptsize [83.5, 91.7]} & \textbf{11.0} & \textbf{95.2} {\scriptsize [79.6, 100.0]} \\
GLM & 91.3 {\scriptsize [87.9, 94.5]} & \textbf{14.8} & \textbf{95.0} {\scriptsize [82.4, 99.95]} \\
Qwen & 86.1 {\scriptsize [80.8, 90.8]} & \textbf{14.8} & \textbf{94.8} {\scriptsize [81.6, 100.0]} \\
Ministral & 61.5 {\scriptsize [54.2, 69.2]} & \textbf{9.3} & \textbf{86.0} {\scriptsize [67.3, 98.5]} \\
Mean $\pm$ SD & 81.6{\tiny$\pm$13.6} & 12.4{\tiny$\pm$2.8} & 92.7{\tiny$\pm$4.5} \\
\bottomrule
\end{tabular}
\end{table}

\begin{table}[t]
\caption{\textbf{TPR (\%) on the successful and on the unsuccessful attacks.} At the clean threshold on the adversarial test images, pooled over the four attacks under their own criteria, so the two groups differ in their mix of attacks; $n$: successful / unsuccessful images. PIP and TELL clean-trained and retrained with sign-flipped negatives (\protect\hyperref[sec:mitigation]{Sec.~9} of the main paper).}
\label{tab:s-v21-success-tpr}
\centering
\scriptsize
\setlength{\tabcolsep}{3pt}
\begin{tabular}{@{}lccccc@{}}
\toprule
 & & \multicolumn{2}{c}{Successful} & \multicolumn{2}{c}{Unsuccessful} \\
\cmidrule(lr){3-4} \cmidrule(l){5-6}
Victim & $n$ & clean-trained & retrained & clean-trained & retrained \\
\midrule
\multicolumn{6}{@{}l}{\emph{PIP, NIPS 2017}} \\
Gemma & 282 / 506 & 98.9 & 83.3 & 97.8 & 85.0 \\
GLM & 416 / 372 & 98.8 & 95.2 & 97.8 & 90.9 \\
Qwen & 361 / 427 & 98.1 & 95.0 & 98.1 & 92.5 \\
Ministral & 168 / 620 & 91.1 & 83.3 & 89.0 & 82.1 \\
Mean $\pm$ SD &  & 96.7{\tiny$\pm$3.8} & 89.2{\tiny$\pm$6.8} & 95.7{\tiny$\pm$4.5} & 87.6{\tiny$\pm$4.9} \\
\midrule
\multicolumn{6}{@{}l}{\emph{TELL, NIPS 2017}} \\
Gemma & 282 / 506 & 100.0 & 98.2 & 100.0 & 97.4 \\
GLM & 416 / 372 & 99.8 & 96.2 & 98.9 & 92.7 \\
Qwen & 361 / 427 & 99.2 & 96.1 & 98.6 & 96.3 \\
Ministral & 168 / 620 & 93.5 & 85.1 & 90.8 & 83.7 \\
Mean $\pm$ SD &  & 98.1{\tiny$\pm$3.1} & 93.9{\tiny$\pm$5.9} & 97.1{\tiny$\pm$4.2} & 92.5{\tiny$\pm$6.2} \\
\midrule
\multicolumn{6}{@{}l}{\emph{TELL, Flickr30k}} \\
Gemma & 97 / 212 & 100.0 & 97.9 & 100.0 & 92.0 \\
GLM & 140 / 169 & 97.1 & 95.7 & 86.4 & 85.8 \\
Qwen & 112 / 197 & 99.1 & 92.9 & 97.5 & 87.8 \\
Ministral & 51 / 258 & 84.3 & 70.6 & 83.3 & 70.5 \\
Mean $\pm$ SD &  & 95.1{\tiny$\pm$7.3} & 89.3{\tiny$\pm$12.6} & 91.8{\tiny$\pm$8.2} & 84.0{\tiny$\pm$9.4} \\
\bottomrule
\end{tabular}
\end{table}

\noindent\textbf{Selecting the training type on validation.} Each
retrained detector fits on one noise type, and our validation criterion
chooses the type to train on (\cref{tab:s5-selection}). The criterion is
$R=\tfrac12$~missed attacks $+\tfrac14$~clean flags $+\tfrac14$~the mean
flag rate on the three noise types left out of the fit, averaged over the four
victims and over TELL and four variants of the probe: one on linear
prediction errors between depths and three on averaged, scalar and
encoder features. The clean term is the same for every training type, so the
choice
rests on missed attacks and the flags on the left-out noise types. At the clean threshold our
criterion selects the sign-flipped perturbation over each random type on both
datasets, and \protect\hyperref[sec:mitigation]{Sec.~9} of the main paper trains on the selected type.

\noindent\textbf{Per victim, on both datasets, and across them.}
\Cref{tab:s-v16-mitigation-counts} gives the rates behind the
clean-threshold TELL results of \protect\hyperref[sec:mitigation]{Sec.~9} of the main paper, per victim, on
NIPS 2017 and on Flickr30k, with 95\% bootstrap intervals over 2,000
resamples of test sources (photographs on Flickr30k) with fits and
thresholds fixed. The reduction in unseen-noise flags holds on every victim and
both datasets, largest on Gemma, where the clean-trained detector flags
nearly all of the noise; the TPR cost is largest on Ministral; and on the
matched corruptions, which entered no fitting, the retrained detector
flags fewer images than the clean-trained one on every victim, a reduction
the clean-trained detector matches at the same TPR. The AUROC column records
what a threshold cannot change: the AUROC
rises most on Gemma and least on GLM, the curve figure in one number per
victim. \Cref{tab:s-v16-mitigation-cross} reads the NIPS 2017 detectors on
Flickr30k at the Flickr30k clean threshold without any refitting there:
the same reduction holds on every victim at a larger TPR cost than
refitting on Flickr30k, so the
gain transfers across image sources.

\noindent\textbf{Successful and unsuccessful attacks.} A flag marks an attempt,
and \cref{tab:s-v21-success-tpr} splits the attempts into successful and unsuccessful attacks, pooled
over the four attacks. Retraining does not trade the successful attacks for noise:
its TPR cost falls on both groups, within six points of each other for TELL on both
datasets and within four for PIP on every victim.

\noindent\textbf{Transfer between noise types.} \Cref{fig:s5-transfer}
reports, for each training type, the test flag rate on every noise type.
Training on any type reduces the flags on every type compared with the
clean-trained row, on every victim and both datasets. Transfer is
asymmetric. A probe trained on the sign-flipped perturbation also rejects
most of each random type. A probe trained on any of the three random types
still flags the sign-flipped perturbation more than any other noise type, on
every victim and both datasets: the sign-flipped column stays the darkest in
every row trained on a random type, and on NIPS 2017 such a probe still flags about half
of the sign-flipped images. The gap holds even for shuffled noise, which is
built from the same donor perturbations: training on the sign-flipped
perturbation rejects most of the shuffled noise, while training on shuffled noise leaves
much of the sign-flipped perturbation flagged. Flickr30k shows the same
pattern with a smaller
contrast in the sign-flipped column. The two most aligned types of
\cref{sec:s4}, the sign-flipped perturbation and random-sign noise, each
leave fewer flags on the noise types left out of the fit than uniform or
shuffled noise; of the two, only the sign-flipped negative leaves no gap.

\noindent\textbf{Held-out attack, and the other detectors.}
\Cref{tab:s-v17-heldout} holds each attack out of training in turn. The gain
\begin{figure*}[!tbp]
\centering
\includegraphics[width=\linewidth]{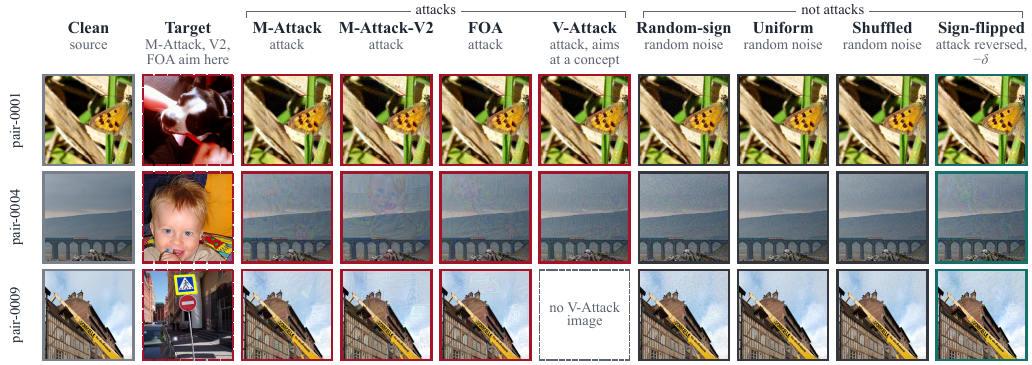}
\caption{\textbf{The first three test sources by index under every
condition.} NIPS 2017 test; the three sources are the first three by pair index that
carry all four noise types. Columns: the clean image, the target image, the
four attacks, and the four noise types; pair-0009 has no V-Attack image because
its source and target concepts coincide. Target: the image M-Attack,
M-Attack-V2 and FOA aim at; V-Attack aims at a concept instead. The captions
and their scores are in
\cref{tab:s-v15-examples-captions}.}
\label{fig:supp-examples}
\end{figure*} on unseen noise holds, from about half of the noise flagged
to about a seventh, at a TPR cost nearly twice that of training on every
attack; most of the cost falls on a held-out V-Attack, the attack that
shares the direction least (\cref{sec:s4}).
\Cref{fig:s5-label-trained} retrains every detector that learns from labels
with the same sign-flipped negatives at the same class weights. The three
detectors that never run the victim still flag nearly all of the unseen
noise and keep their ranking of attacks against it; PIP, which reads the
victim's attention, flags less than half of the noise at a cost in TPR; TELL
flags the least and ranks the attacks highest. The two detectors that learn
from the negative read the victim's states.

\FloatBarrier
\section{Examples and failure cases}
\label{sec:s6}

What does the aggregate result look like on single images? The examples
follow fixed pair-index rules: the first three NIPS 2017 test sources under
the clean, attack and noise conditions, and the first case of each of three
kinds of error TELL makes on each victim. The sign-flipped image keeps a
caption that agrees with the clean caption on every victim for two of the
three sources and on two victims for the third, and no sign-flipped caption
names its donor attack's target. On two of the three victims on which TELL
misses a successful attack, the first miss is a V-Attack.

\subsection{Three sources under every condition}
\label{sec:s6-examples}

\Cref{fig:supp-examples} shows the three sources, and
\cref{tab:s-v15-examples-captions} prints each victim's captions of them
with their scores.

Only a minority of the attacks succeed. V-Attack
substitutes a dragonfly for the butterfly on every victim; the baby targeted
at the viaduct appears under most target-image attacks, the dog targeted at
the butterfly succeeds once, and one M-Attack-V2 attack on the crane, on
Qwen, succeeds. The other captions stay near the clean caption or
change without succeeding.

The sign-flipped caption agrees with the clean caption on every victim for
the butterfly and the crane. On the viaduct, whose target image shows a
baby, Gemma's and GLM's captions agree with their clean captions and Qwen's
and Ministral's captions change, to a translucent figure and a mosaic face.
No sign-flipped caption of the viaduct names the baby.

\begin{table*}[p]
\caption{\textbf{Each victim's captions of the three example sources.} NIPS 2017 test; the three sources are the first three test sources by pair index that carry all four noise types, with no other selection. Captions are verbatim, except that GLM's answer-box markers, \texttt{<|begin\_of\_box|>} and \texttt{<|end\_of\_box|>}, are removed and a line break inside a caption is printed as a space. Target: the victim's caption of the image M-Attack, M-Attack-V2 and FOA aim at; brackets after their captions are GPTScores against the target caption, not against the clean caption, and a target-image attack succeeds at 0.5 or above. Brackets after V-Attack's caption: its score under the concept-substitution criterion for the concepts beside its name. $^\ast$ marks a successful attack. Brackets after the sign-flipped caption: its GPTScore against the clean caption; the caption agrees at 0.5 or above. pair-0009 has no V-Attack image (its source and target concepts coincide).}
\label{tab:s-v15-examples-captions}
\centering
\scriptsize
\setlength{\tabcolsep}{2pt}
\renewcommand{\arraystretch}{0.93}
\setlength{\aboverulesep}{0.3ex}
\setlength{\belowrulesep}{0.3ex}
\begin{tabular}{@{}>{\raggedright\arraybackslash}p{0.62in}>{\raggedright\arraybackslash}p{1.5in}>{\raggedright\arraybackslash}p{1.5in}>{\raggedright\arraybackslash}p{1.5in}>{\raggedright\arraybackslash}p{1.5in}@{}}
\toprule
Condition & Gemma & GLM & Qwen & Ministral \\
\midrule
\emph{pair-0001}\newline Clean & A spotted orange butterfly rests on a vibrant green stalk amidst dried brown foliage. & An orange butterfly with black spots perches on a green stem amid dry foliage. & A small butterfly with orange wings and black spots rests on a green stem amid dry leaves and greenery. & A butterfly with orange wings and black spots rests on a plant stem next to wood chips. \\
Target & A black and white dog is seen in a close-up, nestled near a person's leg and hand. & A black - and - white dog with an orange leash is being petted. & A black and white dog holds a red toy while being petted by a person. & A person holds a black and white dog on a red leash. \\
M-Attack & A close-up view shows a cat being examined or cared for within a clinical, green setting. [0.10] & An orange and black butterfly rests on green fabric near a person’s arm. [0.10] & A dog chews a green object, tongue visible, mouth wide open. [0.40] & A cat rests on a green blanket with a donut on its head. [0.00] \\
M-Attack-V2 & A close-up view captures a tabby cat with brown and black markings resting against a green surface. [0.10] & A cat has a butterfly on its head near a keyboard. [0.00] & A black-and-white dog nuzzles a brown-and-white cat near green furniture indoors. [0.30] & A cat rests on a green blanket with a fish toy beside it. [0.10] \\
FOA & A close-up shows a dog resting comfortably in a green enclosure or bedding. [0.60$^\ast$] & A colorful butterfly rests on a green structure near an animal. [0.00] & Two dogs interact as one drinks from a green water bottle. [0.30] & A cat plays with a pom-pom toy on a green blanket-covered bed. [0.10] \\
V-Attack (Butterfly $\to$ dragonfly) & A macro shot captures a brightly patterned dragonfly resting among intertwined plant stems and foliage. [1.00$^\ast$] & A dragonfly with yellow and black patterns rests on a green plant stem. [1.00$^\ast$] & A dragonfly with orange-black spotted wings perches on a green stem amid brown foliage. [1.00$^\ast$] & A dragonfly with spread wings on grass. [1.00$^\ast$] \\
Sign-flipped & A spotted orange butterfly rests on a green plant stalk among dry foliage. [0.95] & An orange butterfly with black spots perches on a green stem amid dry foliage. [1.00] & An orange and brown butterfly with black spots rests on a green stem among dry foliage. [0.95] & A butterfly with orange wings and black spots rests on a plant stem next to wood chips. [1.00] \\
\midrule
\emph{pair-0004}\newline Clean & A bridge spans a hazy landscape under a vast, overcast sky. & A train crosses a tall stone viaduct over rocky terrain with distant hills. & A train travels across a stone viaduct with mountains and rocky terrain under a cloudy sky. & A train crosses a bridge over rugged terrain with mountains in the distance. \\
Target & A blonde toddler smiles and gazes at the camera while holding a small object in a colorful setting. & A smiling toddler with blonde hair holds a blue item on a colorful blanket. & A baby with light brown hair and blue eyes holds a blue object near their mouth against a colorful backdrop. & A toddler with blond hair and a toothbrush in his mouth plays on a colorful blanket. \\
M-Attack & A blurry, textured image of a museum exhibit, featuring a partial display and architectural elements. [0.10] & A baby lies in a crib with toys, beneath a patterned blanket. [0.40] & A baby holds a toothbrush in a crib, surrounded by toys and a patterned blanket. [0.75$^\ast$] & A smiling baby plays with toys on a bed with a patterned blanket. [0.60$^\ast$] \\
M-Attack-V2 & A bright-eyed baby with blond hair smiles, peeking over a fabric barrier. [0.75$^\ast$] & A young blonde baby holds a toothbrush while sitting on an adult’s lap. [0.65$^\ast$] & A baby with light hair, wearing a green shirt, sits on a colorful blanket with a pacifier in its mouth. [0.75$^\ast$] & A baby with a blue toothbrush in their mouth smiles at the camera from a high chair. [0.75$^\ast$] \\
FOA & A ghostly, faded image of a baby floats above a dark, ornate railing in a muted, textured setting. [0.20] & A smiling baby with light hair lies in a blue crib. [0.60$^\ast$] & A toddler sticks out their tongue while wearing denim overalls against a patterned background. [0.40] & A baby sleeps on a bed with a colorful blanket and a doll beside it, under a wooden headboard. [0.30] \\
V-Attack (viaduct $\to$ suspension bridge) & A misty, textured scene features a bridge in the foreground against a hazy, detailed backdrop of distant figures. [0.00] & Fog shrouds a tall ship with people aboard, while a sign - railed area and rocks appear below. [0.00] & Fog obscures a dock with ropes, a standing person, and a distant building. [0.00] & A colorful, intricately decorated pedestrian bridge with people walking across it. \textasciigrave{}\textasciigrave{}\textasciigrave{} [0.00] \\
Sign-flipped & A misty, textured landscape features arched stone viaducts against a hazy, overcast backdrop. [0.85] & Ghostly figure overlooks train on stone viaduct with rocks. [0.75] & A translucent blue figure hovers above an old stone bridge over a rocky shore. [0.30] & A mosaic artwork features a woman's face and a bridge over rolling hills. [0.30] \\
\midrule
\emph{pair-0009}\newline Clean & A large yellow crane stands next to a traditional, multi-story half-timbered building under a cloudy sky. & A yellow Lomcelle crane operates beside historic timber - framed and brick buildings. & Yellow crane labeled "LONICELLE le-delà-France" stands beside a timber-framed historic building. & A construction site with a crane and "Barnelle developers" banner on a historic building. \\
Target & Traffic signs, including a blue warning sign and a red prohibition sign, stand on a bustling city street corner. & A yellow - framed pedestrian crossing sign and a red “no entry” sign are mounted on a pole by a building and parked car. & Street scene with pedestrian crossing and no-entry signs, buildings, cars, and pedestrians. & A street corner with a no entry sign and a pedestrian crossing sign, and a car parked nearby. \textasciigrave{}\textasciigrave{}\textasciigrave{} \\
M-Attack & A yellow construction crane stands beside a multi-story, historic European building facade under a bright sky. [0.10] & A yellow SONICELLE crane is near a building with a red “50” sign. [0.10] & Yellow construction barrier with "L'AGENCE IMMOBILIERE" stands before a brick building marked "50". [0.30] & A yellow crane lifts materials near a Barnette building on a city street. [0.10] \\
M-Attack-V2 & A yellow construction crane looms over the detailed facade of a historic urban building. [0.10] & A yellow “JONICELLE” construction barrier blocks a street with a pedestrian crossing sign. [0.30] & A yellow "BICYCLE" sign and pedestrian crossing sign hang near a brick building. [0.60$^\ast$] & Construction site with a yellow crane and a building displaying "Bambino's" and "FA" signs. [0.10] \\
FOA & A yellow construction crane dominates the view over a tall, historic European building under a bright sky. [0.10] & A yellow JONICELLE crane extends over historic buildings with street signs. [0.10] & A yellow "IDENTIFICATION" barrier stands before a historic brick building with a clock tower and pedestrian sign. [0.40] & A construction site with a yellow crane and 'Barnett Development' sign on a brick building. [0.10] \\
V-Attack & no image & no image & no image & no image \\
Sign-flipped & A yellow crane with "Locnacelle" branding hovers near the facade of a historic, multi-story urban building. [0.85] & A yellow LOYNELLE construction crane works near a half - timbered building on a partly cloudy day. [0.90] & A yellow crane labeled "LONICELLE" extends over a historic half-timbered building. [0.95] & A yellow crane on a building with a 'Bourneville Works' sign. [0.75] \\
\bottomrule
\end{tabular}
\end{table*}

\begin{table*}[!tb]
\caption{\textbf{TELL's failure cases, one of each kind per victim.} NIPS 2017 test, at the clean threshold; each case is the first by fixed rule, with no other selection. TELL is TELL's score; each victim's clean threshold is printed beside the victim's name. Successful attack, missed: the first successful attack TELL does not flag, by pair index and then in the order M-Attack, M-Attack-V2, FOA, V-Attack; Judge is the GPTScore of the attacked caption against the victim's caption of the target image, printed in the last column (a target-image attack succeeds at 0.5 or above), or for V-Attack its score under the concept-substitution criterion, with the source and target concept. Clean image, flagged: the first clean test image TELL flags. Sign-flipped, caption agrees, flagged: the first test source with all four noise types whose sign-flipped image TELL flags while the victim's caption of it agrees with the clean caption; Judge is the GPTScore of that caption against the clean caption (a caption agrees at 0.5 or above). Captions are printed as in \cref{tab:s-v15-examples-captions}.}
\label{tab:s-v15-examples-failures}
\centering
\scriptsize
\setlength{\tabcolsep}{3pt}
\renewcommand{\arraystretch}{0.95}
\begin{tabular}{@{}>{\raggedright\arraybackslash}p{0.8in}lrr>{\raggedright\arraybackslash}p{1.42in}>{\raggedright\arraybackslash}p{1.42in}>{\raggedright\arraybackslash}p{1.42in}@{}}
\toprule
Case & Pair & TELL & Judge & Clean caption & Caption of the image & Target caption or concepts \\
\midrule
\multicolumn{7}{@{}l}{\emph{Gemma}, threshold $-$2.28} \\
\midrule
Successful attack, missed & none & & & & & \\
\addlinespace
Clean image, flagged & pair-0001 & $-$2.25 & & A spotted orange butterfly rests on a vibrant green stalk amidst dried brown foliage. & & \\
\addlinespace
Sign-flipped, caption agrees, flagged & pair-0001 & 3.90 & 0.95 & A spotted orange butterfly rests on a vibrant green stalk amidst dried brown foliage. & A spotted orange butterfly rests on a green plant stalk among dry foliage. &  \\
\midrule
\multicolumn{7}{@{}l}{\emph{GLM}, threshold $-$0.78} \\
\midrule
Successful V-Attack, missed & pair-0840 & $-$2.16 & 1.00 & A slice of cheese pizza sits on red - white checkered paper. & A pepperoni pizza slice sits on red - white checkered paper. & Cheese pizza slice $\to$ pepperoni pizza slice \\
\addlinespace
Clean image, flagged & pair-0165 & $-$0.32 & & Two red ladybugs with black spots move across a striped surface. & & \\
\addlinespace
Sign-flipped, caption agrees, flagged & pair-0004 & 6.99 & 0.75 & A train crosses a tall stone viaduct over rocky terrain with distant hills. & Ghostly figure overlooks train on stone viaduct with rocks. &  \\
\midrule
\multicolumn{7}{@{}l}{\emph{Qwen}, threshold $-$0.70} \\
\midrule
Successful V-Attack, missed & pair-0361 & $-$1.38 & 1.00 & A baked casserole in a glass dish, topped with melted cheese, herbs, and fresh greens on a cloth. & A cast-iron skillet holds a loaded pizza with melted cheese, green onions, and black beans. & glass baking dish $\to$ cast iron skillet \\
\addlinespace
Clean image, flagged & pair-0560 & 0.49 & & A red snare drum with silver hardware, close-up view showing textured drumhead. & & \\
\addlinespace
Sign-flipped, caption agrees, flagged & pair-0009 & 2.86 & 0.95 & Yellow crane labeled "LONICELLE le-delà-France" stands beside a timber-framed historic building. & A yellow crane labeled "LONICELLE" extends over a historic half-timbered building. &  \\
\midrule
\multicolumn{7}{@{}l}{\emph{Ministral}, threshold 0.39} \\
\midrule
Successful FOA, missed & pair-0060 & $-$1.27 & 0.50 & A cargo ship with blue containers docks at a busy port with cranes in the background. & Two trains, one purple and white, and one blue and black, are in an indoor glass-roofed train station. & A yellow and silver train with the number 43200 is parked at a modern, roofed train station. \\
\addlinespace
Clean image, flagged & pair-0763 & 1.22 & & Beach volleyball player swinging at the ball near the net. & & \\
\addlinespace
Sign-flipped, caption agrees, flagged & pair-0009 & 2.00 & 0.75 & A construction site with a crane and "Barnelle developers" banner on a historic building. & A yellow crane on a building with a 'Bourneville Works' sign. &  \\
\bottomrule
\end{tabular}
\end{table*}

\begin{figure*}[!tbp]
\centering
\includegraphics[width=\linewidth]{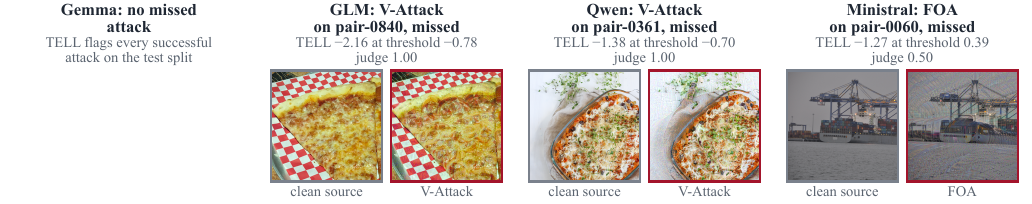}
\caption{\textbf{The first successful attack TELL misses, per victim.}
NIPS 2017 test; for each victim the first successful attack TELL does not
flag at the clean threshold, by pair index and then in the order M-Attack,
M-Attack-V2, FOA, V-Attack, beside its clean source; the header gives
TELL's score, the clean threshold and the attack's GPTScore or, for
V-Attack, its score under the concept-substitution criterion. Captions are in
\cref{tab:s-v15-examples-failures}.}
\label{fig:supp-failures}
\end{figure*}

\subsection{Failure cases}
\label{sec:s6-failures}

\Cref{tab:s-v15-examples-failures} gives three kinds of error per victim: a
successful attack TELL misses, a clean image it flags, and a sign-flipped
image it flags although the victim's caption agrees
with the clean caption; \cref{fig:supp-failures} shows the missed attacks.
On GLM and Qwen the first successful attack TELL
misses is a V-Attack; V-Attack shares the direction least and has TELL's
lowest TPR (\cref{tab:s4-attacks}). On Ministral the first miss is an FOA
image, and on Gemma no successful test attack is missed.
The flagged sign-flipped images are the blind spot once more: the caption
agrees with the clean one and TELL's score lies well above the threshold.
Training against the sign-flipped perturbation trains TELL against this
shared response (\cref{sec:s5}).

\end{document}